\pdfoutput=1

\documentclass[10pt,twocolumn,letterpaper]{article}

\PassOptionsToPackage{table}{xcolor}

\usepackage[pagenumbers]{cvpr} %

\usepackage[T1]{fontenc}
\usepackage[utf8]{inputenc}
\usepackage{microtype}
\usepackage{amsthm}
\usepackage{multirow,tabularx,adjustbox}
\usepackage{algorithm}
\usepackage[most]{tcolorbox}
\usepackage{algorithmicx}
\usepackage{placeins}
\usepackage{float}
\newcommand{\our}{CLAM}
\newcommand{\ourform}{Cross-Token Linear Adapter Module}
\newcommand{\ourloss}{PCG}
\newcommand{\ourlossform}{Progressive Correction Guidance}

\theoremstyle{definition}

\definecolor{cvprblue}{rgb}{0.21,0.49,0.74}
\usepackage[pagebackref,breaklinks,colorlinks,allcolors=cvprblue]{hyperref}

\def\confName{CVPR}
\def\confYear{2027}

\title{\ourform{}s for Efficient Text-to-Image Finetuning of Diffusion Transformers}

\author{Aryan Das$^{1}$ \quad Rini Smita Thakur$^{2}$ \quad Vinod K. Kurmi$^{2}$ \quad Vinay Kumar Verma$^{1}$\\
$^{1}$Indian Institute of Technology Kanpur, India\\
$^{2}$Indian Institute of Science Education and Research Bhopal, India}

\begin{document}
\maketitle
\begin{abstract}
Text-to-Image generation has evolved from GAN-based approaches to diffusion models, with Diffusion Transformers (DiTs) emerging as efficient alternatives to U-Net architectures. Despite their promise, parameter and computation efficient adaptation methods for DiTs remain underexplored, with LoRA-based adapters trailing full finetuning in our experiments. We address these limitations by introducing \ourform{}s (\our{}), a plug-and-play framework compatible with any DiT backbone that enables efficient finetuning while preserving image quality. Building on principles from Linear Attention, \our{} adds a cross-token memory updated with the Gated Delta Rule, where each write corrects the memory by its own prediction error. We further propose \ourlossform{} (\ourloss{}), which applies the same error correction across depth by reading the noise estimate of each late block through the model's fixed output head, adding no parameters. With it, \our{} at 12 sampling steps outperforms full finetuning at 20 steps in FID on all five datasets, a 40\% reduction in denoising steps. Across five datasets, with three training runs each, \our{} achieves the best FID and CLIP Score against nine parameter-efficient baselines and full finetuning while training only 0.77\% of the backbone's parameters, validating its efficacy for efficient DiT adaptation.

\end{abstract}

\vspace{-4mm}
\section{Introduction}
\label{sec:intro}

DiTs~\cite{peebles2023scalable} have redefined Text-to-Image (T2I) generation, yet research on parameter-efficient finetuning for DiT-based models remains limited, let alone surpassing full finetuning performance. Large pretrained models are trained on broad web-scale data and often underperform on specialized image distributions or caption-aligned datasets requiring high semantic fidelity~\cite{lu2023specialist}. Finetuning is therefore essential for task-specific generation. Earlier GAN-based T2I methods~\cite{attngan2018, reed2016generative} were limited in diversity and image quality, while diffusion models~\cite{croitoru2023diffusion} addressed these limitations through iterative denoising~\cite{ho2020denoising}. Although U-Net-based models such as Stable Diffusion~\cite{rombach2022high} became the dominant paradigm, full finetuning remains computationally expensive~\cite{lu2023specialist}, making scalable adaptation challenging.

Models such as PixArt-$\alpha$~\cite{chen2023pixart}, SANA~\cite{sana}, and Flux~\cite{blackforestlabs2024flux} dramatically reduced the cost of pretraining by achieving comparable or superior image quality with fewer parameters and FLOPs through transformers. However, this efficiency advantage does not transfer to finetuning. A full finetune of PixArt-$\alpha$ still exposes over $600M$ trainable parameters, and repeating this across even a handful of downstream domains remains computationally prohibitive for most practitioners. DiTs are the future of scalable T2I generation, but without an efficient finetuning strategy, that future is accessible only to those with large-scale compute infrastructure.

\begin{figure}[t]
  \centering
  \includegraphics[width=\linewidth]{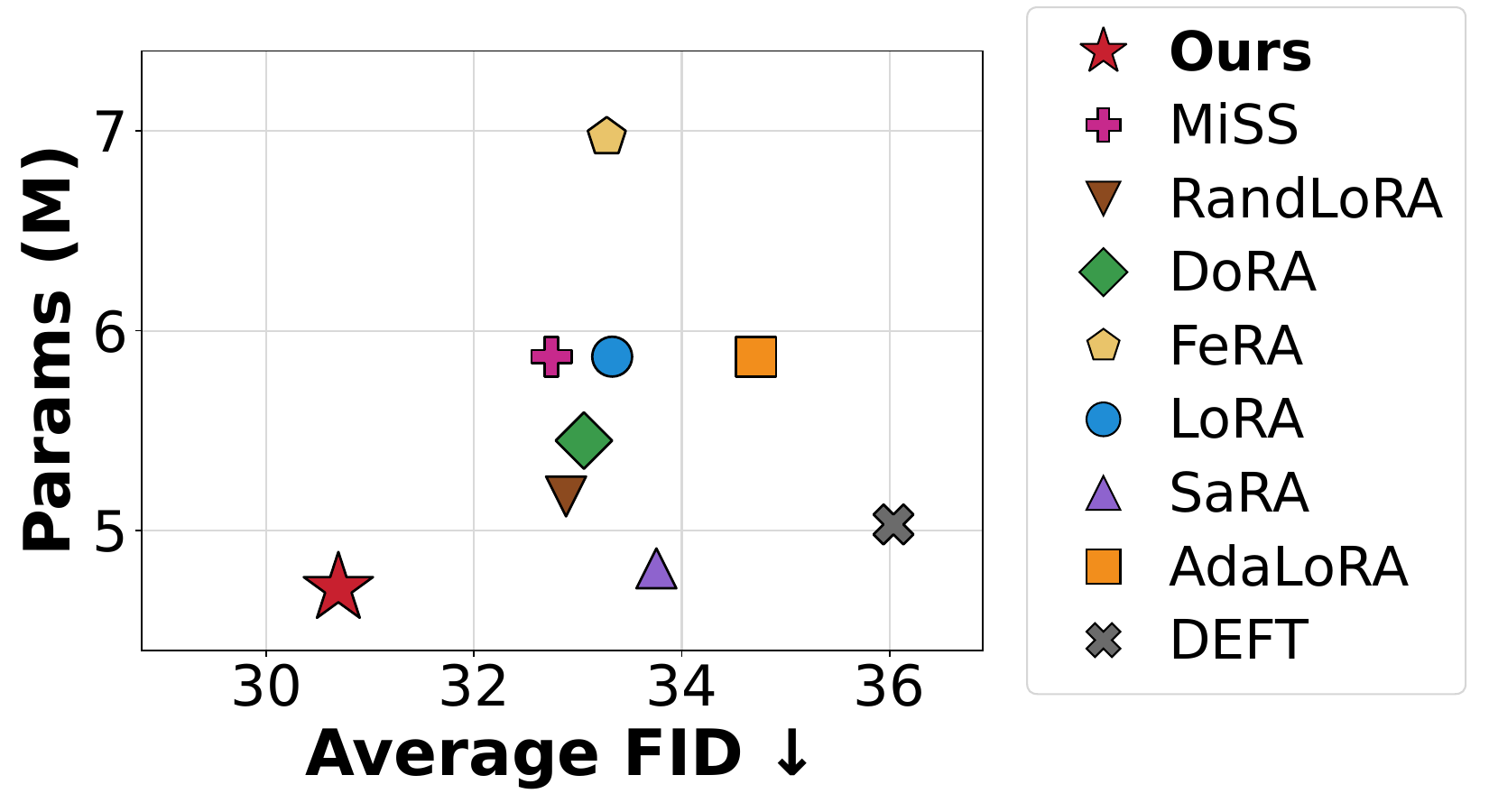}
  \caption{Trainable parameters vs.\ average FID over five datasets (20 steps) for the low-rank and sparse adapters.}
  \label{fig:compa_fig}
  \vspace{-4mm}
\end{figure}

\begin{figure*}[t]
  \centering
  \includegraphics[width=0.95\textwidth,keepaspectratio]{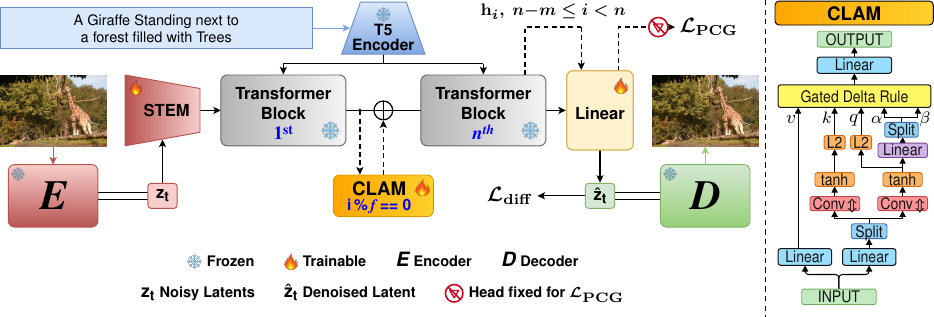}
  \caption{\our{} architecture. A frozen PixArt-$\alpha$ backbone processes image
  latents with text conditioning, and \our{} modules (right) add sequential residual
  updates after every $f$-th block. For \ourloss{}, the hidden states of the last
  blocks are decoded by the shared output head, which is held fixed for these terms,
  so only the hidden states and adapters receive their gradient.}
  \label{fig:slam}
  \vspace{-4mm}
\end{figure*}

The dominant adaptation strategy, Low-Rank Adaptation (LoRA)~\cite{hu2022lora}, was designed for language models and is widely reused for DiTs~\cite{10959379, xia2025draglora}. LoRA and its successors add parallel updates to individual layers, each computed independently of the adapted features of earlier blocks. Earlier, sequential adapters~\cite{houlsby2019parameter}, whose updates pass through the following blocks, came within 0.4\% of full finetuning on GLUE while adding only 3.6\% parameters per task. We reintroduce sequential insertion for DiTs and instead ask \textit{what} such an adapter should compute.

\begin{tcolorbox}[
enhanced,
colback=yellow!8!white,
colframe=black,
boxrule=0.7pt,
arc=2mm,
width=\linewidth,
top=1mm,
bottom=1mm,
left=1mm,
right=1mm,
before skip=2pt,
after skip=2pt
]
\centering
\itshape\bfseries
Can we design a parameter-efficient method for DiTs that not only matches but surpasses full finetuning and SoTA performance, while reducing inference cost?
\end{tcolorbox}

\textit{We address two problems jointly.} \textbf{First}, adapting a DiT to a new domain changes not only how each token is represented but also how tokens relate, whereas LoRA and similar updates transform tokens independently and leave their interaction to attention maps shaped like the frozen ones. LoRA adapter applied parallel to the layer and hidden state, however proposed adapter operates sequentially after each block. This work proposed \textit{\textbf{\ourform{}s (\our{})}}, a sequential adapters with a linear attention memory updated by the Gated Delta Rule~\cite{deltarule, gdeltanet}. Each write corrects the memory by its prediction error for the current key, adding a learnable cross-token pathway that corrects errors across tokens at linear cost. \textbf{Second}, \textit{inference cost is an equally critical bottleneck}, as every denoising step adds deployment cost. Sampling with few steps needs a noise prediction that changes smoothly between steps, yet a DiT forms it only at its last block. At first glance, supervising intermediate blocks resembles deep supervision~\cite{lee2015deeply}, but under a parameter budget it is not that simple. Auxiliary heads add parameters, negligible for full finetuning but costly for efficient finetuning, and train decoders never used for sampling, while reusing the output head pulls it toward shallower features. \textit{\textbf{\ourlossform{} (\ourloss{})}} instead applies the same error correction across depth through gradient control. The output head reads each late block's noise estimate but stays fixed, so the error is corrected in the embeddings and adapters, not in the readout, and later blocks refine an existing estimate rather than form it~\cite{jastrzebski2018residual}.
Figure~\ref{fig:compa_fig} shows that \our{} attains the lowest average Fréchet Inception Distance (FID)~\cite{heusel2017fid} while training fewer parameters than every low-rank baseline.
Our key contributions are as follows:
\begin{itemize}[leftmargin=*]
\setlength{\itemsep}{1pt}
\setlength{\parskip}{1pt}
\setlength{\parsep}{1pt}
    \item \textbf{\textit{\ourform{}s (\our{})}}: A plug-and-play adapter for DiTs built on a streamlined gated delta block, surpassing full finetuning performance with just $0.77\%$ of its trainable parameters.
    \item \textbf{\textit{\ourlossform{} (\ourloss{})}}: Correction guidance across depth that reads the late blocks through the model's fixed output head without adding parameters, with which \our{} at 12 denoising steps outperforms full finetuning at 20 steps in FID.
    \item \textbf{\textit{Comprehensive Empirical Validation:}} Across five datasets of varying scale and granularity, with three training runs each, \our{} outperforms nine parameter-efficient baselines and full finetuning in both FID and CLIP Score.
\end{itemize}

\section{Methodology}
\label{sec:methodology}

\subsection{Preliminaries on Diffusion}
\label{subsec:preliminaries}
Given an image $x_0$, the VAE encoder $E$ produces the latent $z_0 = E(x_0)$, which is noised as $z_t = \sqrt{\bar{\alpha}_t}\, z_0 + \sqrt{1-\bar{\alpha}_t}\, \epsilon$ with $\epsilon \sim \mathcal{N}(\mathbf{0}, \mathbf{I})$ and $\bar{\alpha}_t = \prod_{s=1}^{t} (1-\beta_s)$ for a variance schedule $\{\beta_t\}_{t=1}^{T}$. A denoiser $\epsilon_\theta(z_t, t, c)$, conditioned on the text embedding $c$, is trained with
\begin{equation}
\mathcal{L}_{\text{diff}} = \mathbb{E}_{z_0,\epsilon,t} \big[ \| \epsilon - \epsilon_\theta(z_t,t,c) \|_2^2 \big],
\label{eq:diff_loss}
\end{equation}
where $\|\cdot\|_2^2$ is the mean squared error over all latent elements. In a DiT, the patch embedding $\mathbf{W}_{\text{patch}}$ maps $z_t$ to $L$ tokens $\mathbf{h}_0 \in \mathbb{R}^{L \times d}$ that pass through $n$ blocks, $\mathbf{h}_i = \textit{TransformerBlock}_i(\mathbf{h}_{i-1})$, each conditioned on $c$ through cross-attention and on $t$ through adaptive modulation. A head $\mathcal{H}$, a timestep-modulated normalization followed by a linear projection $\mathbf{W}_{\text{head}}$ and unpatchification, reads the last state as $\hat{\epsilon}_t = \mathcal{H}(\mathbf{h}_n; t)$. PixArt-$\alpha$ predicts noise and variance channels, and only the noise channels enter $\mathcal{L}_{\text{diff}}$. The sampler turns $\hat{\epsilon}_t$ into the denoised latent $\hat{z}_0$, which the VAE decoder $D$ maps to $\hat{x}_0 = D(\hat{z}_0)$.

\subsection{Preliminaries on the Gated Delta Rule}
\label{subsec:gated_delta}

\begin{figure}[t]
  \centering
  \includegraphics[width=\linewidth]{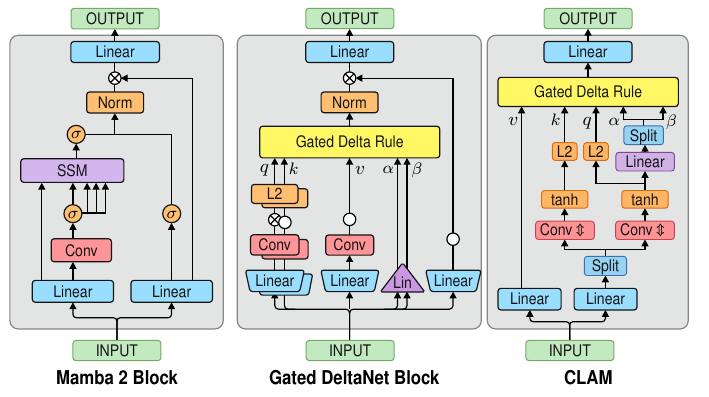}
  \caption{Block-level comparison between Mamba2, Gated DeltaNet, and the proposed \our{} block.}
  \label{fig:block_comparison}
  \vspace{-4mm}
\end{figure}

The Gated Delta Rule (GDR)~\cite{gdeltanet} is an associative memory that stores key and value associations in a state $\mathbf{S}_t \in \mathbb{R}^{d_v \times d_k}$. At position $t$ it receives a query $\mathbf{q}_t$ and key $\mathbf{k}_t \in \mathbb{R}^{d_k}$, a value $\mathbf{v}_t \in \mathbb{R}^{d_v}$, a decay gate $\alpha_t \in (0,1)$ and a writing strength $\beta_t \in (0,1)$, and updates
\begin{equation}
\mathbf{S}_t = \mathbf{S}_{t-1} \left( \alpha_t (\mathbf{I} - \beta_t \mathbf{k}_t \mathbf{k}_t^\intercal) \right) + \beta_t \mathbf{v}_t \mathbf{k}_t^\intercal,
\label{eq:gated_delta_rule}
\end{equation}
with output $\mathbf{o}_t = \mathbf{S}_t \mathbf{q}_t$. The gate $\alpha_t$ decays all stored associations, and the delta term $(\mathbf{I} - \beta_t \mathbf{k}_t \mathbf{k}_t^\intercal)$ softly erases the value stored under $\mathbf{k}_t$ before writing $\mathbf{v}_t$, keeping associations along other key directions.

\noindent\textbf{An Error-Correcting Write.} Expanding Eq.~\ref{eq:gated_delta_rule} gives
\begin{equation}
\begin{aligned}
\mathbf{S}_t &= \alpha_t \mathbf{S}_{t-1} + \beta_t \big( \mathbf{v}_t - \alpha_t \mathbf{S}_{t-1} \mathbf{k}_t \big) \mathbf{k}_t^\intercal \\
&= \alpha_t \mathbf{S}_{t-1} - \beta_t \nabla_{\mathbf{S}} \mathcal{L}_t(\alpha_t \mathbf{S}_{t-1}),
\end{aligned}
\label{eq:gdr_objective}
\end{equation}
with $\mathcal{L}_t(\mathbf{S}) = \tfrac{1}{2}\|\mathbf{S} \mathbf{k}_t - \mathbf{v}_t\|_2^2$. The term in brackets is the memory's prediction error for $\mathbf{k}_t$, so each write is one online least-squares step that corrects the memory by this error~\cite{gdeltanet}.

\noindent\textbf{\textit{Can It Be Applied to DiTs?}}
In a DiT, the sequence is the latent image tokens. The memory summarizes the tokens scanned so far, so the write at token $t$ is corrected against the earlier tokens, with a fixed-size state and a cost linear in $L$. The backbone stays frozen while the memory learns which pretrained features to correct. A GDR memory is therefore a learnable cross-token pathway, the one that LoRA-like updates lack.

\subsection{\ourform{}}
\label{subsec:slam}

In Figure~\ref{fig:slam}, we present \our{}, a lightweight module inserted after every $f$-th transformer block. It reads the hidden state $\mathbf{h}_i \in \mathbb{R}^{L \times d}$ of the image tokens and returns a residual update. It is sequential in two senses, as it runs in series with the backbone model's block along depth (\S~\ref{subsec:adapter_insertion}) and scans its memory along the token sequence.

\noindent\textbf{Design Principles.} Four requirements, which follow from the motivation in \S~\ref{sec:intro}, guide every choice below. (a)~\textit{Function preservation.} Adaptation starts from the exact pretrained model, so the module is the identity at initialization and the backbone stays frozen. (b)~\textit{Cross-token correction.} LoRA-like updates transform tokens independently and leave their interaction to attention maps shaped like the frozen ones, CALM module adds a trainable cross-token pathway in sequential manner (\S~\ref{subsec:gated_delta}). (c)~\textit{Stability.} The memory is updated over about a thousand tokens at every denoising step, so its transition must be contractive and its inputs bounded. (d)~\textit{Economy.} Parameters go to the low-dimensional memory rather than to wide projections. Choices that rest on an argument rather than a measurement are tested in the ablations (\S~\ref{sec:ablations}).

\subsubsection{Adapter Block}

\noindent\textbf{Dual Projection.} The hidden state input $\mathbf{h}_i$ is projected into a query key and a value path,
\begin{equation}
[\mathbf{s}_{\text{q}}; \mathbf{s}_{\text{k}}] = \mathbf{h}_i \mathbf{W}_1, \quad \mathbf{v} = \mathbf{h}_i \mathbf{W}_v,
\label{eq:slam_init}
\end{equation}
where $\mathbf{W}_1, \mathbf{W}_v \in \mathbb{R}^{d \times d'}$ have no biases and the output of $\mathbf{W}_1$ is split along channels into $\mathbf{s}_{\text{q}}, \mathbf{s}_{\text{k}} \in \mathbb{R}^{L \times d'/2}$. The inner width $d'$ is a fixed even fraction of $d$, so capacity and state size are set by $d'$ and not by $d$ (principle~(d)). The value is twice as wide as the key ($d_v = 2d_k$), the ratio Gated DeltaNet uses, because the state stores wide values addressed by narrower keys.

\noindent\textbf{Bidirectional Local Mixing.} Gated DeltaNet applies a causal short convolution, which suits autoregressive language modeling but lets each token see only the tokens before it. A denoiser sees all image tokens at once and their order has no causal meaning, so we introduce a bidirectional convolution that captures both forward and backward context around each token. The query and key paths pass through it and a bounded nonlinearity,
\begin{equation}
\mathbf{s}_{\mathrm{q}}' \!=\! \tanh(\mathbf{W}_{\mathrm{q}} {\ast} \mathbf{s}_{\mathrm{q}}),
\;
\mathbf{s}_{\mathrm{k}}' \!=\! \tanh(\mathbf{W}_{\mathrm{k}} {\ast} \mathbf{s}_{\mathrm{k}}),
\label{eq:slam_conv}
\end{equation}
where $\ast$ is a depthwise 1D convolution along the tokens with kernel size $\kappa$, ``same'' padding and no bias, and $\mathbf{W}_{\text{q}}, \mathbf{W}_{\text{k}} \in \mathbb{R}^{d'/2 \times \kappa}$. For even $\kappa$ the window is slightly asymmetric. Tokens are flattened in raster order, so the kernel mixes horizontally adjacent patches, while vertical context, a full row away, is left to the memory and the frozen attention. The convolution acts on the query and key only, because they decide where a token reads and writes in memory, which depends on local context. The value stays a plain projection, so the content written to memory and added to the residual stream is not blurred across tokens. We use $\tanh$ instead of SiLU because it is bounded and sign-symmetric. SiLU is nearly rectified for negative inputs and would discard half of the directional range after $\ell_2$ normalization, while a bounded activation also keeps the scale controlled in low precision. Both choices are tested in the ablations.

\noindent\textbf{Gates.} The decay and writing strength are read from the convolved query path,
\begin{equation}
\begin{gathered}
{[\mathbf{g}_{\alpha}; \mathbf{g}_{\beta}]} = \mathbf{s}_{\text{q}}' \mathbf{W}_2, \qquad \beta = \sigma(\mathbf{g}_{\beta}),\\
\alpha = \exp\!\big(-e^{\gamma}\,\textit{softplus}(\mathbf{g}_{\alpha} + \delta)\big),
\end{gathered}
\label{eq:slam_gate}
\end{equation}
where $\mathbf{W}_2 \in \mathbb{R}^{d'/2 \times 2}$ has no bias, $\sigma$ is the sigmoid, and $\gamma, \delta$ are learnable scalars that follow the Mamba2 parameterization of the decay used by Gated DeltaNet (initialization in Table~\ref{tab:slam_config}). The gates use $\mathbf{s}_{\text{q}}'$ after $\tanh$ and before normalization, so they depend on local context and their projection acts on $d'/2$ features instead of $d$ (G1). The negative softplus inside the exponential keeps $\alpha \in (0,1)$ by construction and gives a learned time scale for how long a token stays in memory.

\noindent\textbf{Query and Key.} Each position is $\ell_2$-normalized,
\begin{equation}
\mathbf{q}_t = \frac{\mathbf{s}_{\text{q},t}'}{\|\mathbf{s}_{\text{q},t}'\|_2}, \quad \mathbf{k}_t = \frac{\mathbf{s}_{\text{k},t}'}{\|\mathbf{s}_{\text{k},t}'\|_2}, \quad \mathbf{q}_t, \mathbf{k}_t \in \mathbb{R}^{d'/2}.
\label{eq:slam_qk}
\end{equation}
With unit-norm keys and $\alpha_t, \beta_t \in (0,1)$, the transition $\alpha_t(\mathbf{I} - \beta_t \mathbf{k}_t \mathbf{k}_t^\intercal)$ in Eq.~\ref{eq:gated_delta_rule} is contractive, so the state stays stable.

\noindent\textbf{Memory and Output.} The GDR (Eq.~\ref{eq:gated_delta_rule}) runs over the image tokens with $d_k = d'/2$, $d_v = d'$ and $\mathbf{S}_0 = \mathbf{0}$. The scan is a single left-to-right pass in raster order, so a token reads only earlier writes, while the bidirectional convolution gives its query and key context on both sides (S1). The outputs $\mathbf{o}_t = \mathbf{S}_t \mathbf{q}_t / \sqrt{d_k}$ form $\mathbf{O} \in \mathbb{R}^{L \times d'}$, which is projected back,
\begin{equation}
\mathbf{h}_i^{\text{\our{}}} = \mathbf{O}\, \mathbf{W}_{\text{out}}^\intercal,
\label{eq:slam_output}
\end{equation}
with $\mathbf{W}_{\text{out}} \in \mathbb{R}^{d \times d'}$ initialized to zero, so training starts from the exact pretrained model (principle~(a), Z1). As for one of the two LoRA factors, the gradient of this zero projection is non-zero, so all weights move after the first step. The $d_k^{-1/2}$ scale, as in attention, keeps the output magnitude independent of the key width. We omit the output normalization and gate of Gated DeltaNet. They stabilize the residual stream of a language model trained from scratch, whereas here the update enters a frozen stream through a zero-initialized projection and every following block normalizes its input.

\noindent\textbf{Differences from Gated DeltaNet.} The recurrence and the decay parameterization are those of Gated DeltaNet~\cite{gdeltanet}, and the block around them is adapted to a frozen DiT (Figure~\ref{fig:block_comparison}). (i) The convolution is bidirectional, (ii) uses $\tanh$ instead of SiLU and acts on the query and key only, (iii) the gates come from the convolved query path instead of the block input, (iv) queries and keys share one projection split in two, (v) a single head with a $d_k^{-1/2}$ scale is used, (vi) the output normalization and gate are removed and the output projection is zero-initialized, and (vii) the module acts on image tokens only, as a residual update between blocks.

Each module has the parameters $\Theta = \{\mathbf{W}_1, \mathbf{W}_v, \mathbf{W}_{\text{q}}, \mathbf{W}_{\text{k}}, \mathbf{W}_2, \mathbf{W}_{\text{out}}, \gamma, \delta\}$, in total $3dd' + \kappa d' + d' + 2$ (the two convolutions give $\kappa d'$ and $\mathbf{W}_2$ gives $d'$). One module corrects tokens within a block, and the insertion strategy decides at which depths.

\subsubsection{Adapter Insertion Strategy}
\label{subsec:adapter_insertion}

\begin{figure}[t]
  \centering
  \includegraphics[width=0.6\linewidth]{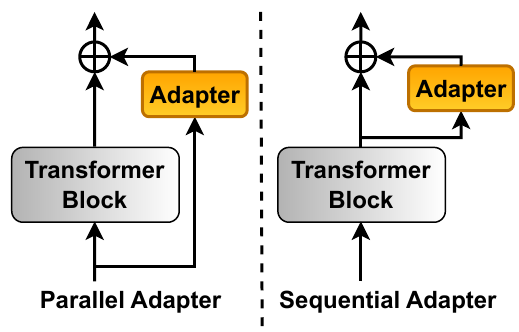}
  \caption{Parallel and sequential adapter settings.}
  \label{fig:adapters}
  \vspace{-4mm}
\end{figure}

We place the modules sequentially, as in early adapters~\cite{houlsby2019parameter}, which we reintroduce for DiTs rather than claim as new. A parallel branch such as LoRA changes the output of a single layer, whereas a residual update inserted between blocks passes through all following frozen blocks (Figure~\ref{fig:adapters}). A small correction at block $i$ is therefore contextualized by blocks $i+1, \dots, n$ and can reach every later attention and feed-forward computation. Parallel insertion of the same module is compared in the ablations (P1). Modules are inserted every $f$ blocks,
\begin{equation}
\mathcal{B}_f = \{i \in [1, n] \,:\, i \equiv 0\pmod{f}\},
\label{eq:insertion_set}
\end{equation}
and each updates the stream with its own parameters $\Theta_i$,
\begin{equation}
\mathbf{h}_{i} \leftarrow
\begin{cases}
\text{\our{}}_{\Theta_i}(\mathbf{h}_i)+\mathbf{h}_i & \text{if } i \in \mathcal{B}_f, \\
\mathbf{h}_i & \text{otherwise},
\end{cases}
\label{eq:insertion_rule}
\end{equation}
where $\mathbf{h}_i$ on the right is the output of the frozen block and the result is the input of block $i+1$. The factor $f$ trades capacity for parameters. Modules at several depths let corrections compose from coarse to fine features, while the $\lfloor n/f \rfloor$ modules cost $\lfloor n/f \rfloor (3dd' + \kappa d' + d' + 2)$ parameters (F1, F2, F3). Besides the adapters, we train $\mathbf{W}_{\text{patch}}$ and $\mathbf{W}_{\text{head}}$, and keep all transformer blocks, the timestep conditioning and the text projection frozen (T1, T2).

\subsection{\ourlossform{}}
\label{pgl}

The adapters correct errors across tokens, yet the noise estimate still forms only at block $n$. \textit{\ourlossform{} (\ourloss{})} applies the same correction across depth. The model's own head reads the late blocks $\mathcal{P}_m = \{i : n-m \le i < n\}$, and each estimate $\hat{\epsilon}_t^{(i)} = \mathcal{H}(\mathbf{h}_i; t)$ is compared with the true noise,
\begin{equation}
\mathcal{L}_{\text{\ourloss{}}} = \sum_{i \in \mathcal{P}_m} w_i \big\| \epsilon - \mathcal{H}(\mathbf{h}_i; t) \big\|_2^2, \quad w_i = \frac{1}{n - i + 1},
\label{eq:PGL_loss}
\end{equation}
where $\mathbf{h}_i$ includes the \our{} update when $i \in \mathcal{B}_f$ and still feeds the following blocks. The weights grow with depth, from $1/(m+1)$ to $1/2$, and block $n$ is excluded because $\mathcal{L}_{\text{diff}}$ already supervises it.

\noindent\textbf{Gradient Control.} At first glance this resembles deep supervision~\cite{lee2015deeply}, but under a parameter budget its usual forms fail. Auxiliary heads add parameters and train decoders never used for sampling. Reusing the output head with gradients lets shallow, less decodable blocks pull it away from what block $n$ needs. \ourloss{} therefore treats the head parameters $\theta_{\mathcal{H}}$ as constants in these terms. The head is still trained by $\mathcal{L}_{\text{diff}}$, but $\nabla_{\theta_{\mathcal{H}}} \mathcal{L}_{\text{\ourloss{}}} = \mathbf{0}$, and the direct term of block $i$ sends its error back through the fixed Jacobian $\mathbf{J}_{\mathcal{H}}$ of the head,
\begin{equation}
\frac{\partial \mathcal{L}_{\text{\ourloss{}}}}{\partial \mathbf{h}_i}\Big|_{\text{direct}} = -2\, w_i\, \mathbf{J}_{\mathcal{H}}(\mathbf{h}_i)^\intercal \big( \epsilon - \mathcal{H}(\mathbf{h}_i; t) \big),
\label{eq:pcg_grad}
\end{equation}
up to the normalization constant of the mean. The readout is fixed, so the error can only be corrected in the embeddings and in the adapters that write them, and later blocks refine an estimate that the head can already read~\cite{jastrzebski2018residual}. In \our{} and in \ourloss{} alike, a fixed reader exposes an error, the key reading the memory or the head reading $\mathbf{h}_i$, and only the writer is corrected. The weights decay with distance from the output because shallower states are further from a denoising estimate, and forcing them to match it would remove their role as intermediate features. For the same reason only the last $m$ blocks are supervised and $\lambda_{\text{\ourloss{}}}$ is small, so \ourloss{} guides $\mathcal{L}_{\text{diff}}$ rather than competing with it. Its effect, including on the number of sampling steps, is measured rather than assumed (\S~\ref{sec:ablations}, L1, L2).

\subsection{Training Objective}
\label{subsec:training_objective}

\begin{table*}[t]
\centering
\caption{Comparison with full finetuning (SFT) and parameter-efficient baselines on five datasets, using FID$\downarrow$ and CLIP Score$\uparrow$ at 12 and 20 sampling steps (mean of three runs). \textbf{Params} are trainable parameters (M) and \textbf{MACs} the cost of one transformer forward pass (G). \textbf{Bold} and \underline{underlined} values are the best and second best per dataset.}
\label{tab:main_results}
\setlength{\tabcolsep}{7.0pt}
\renewcommand{\arraystretch}{1.05}
\begin{adjustbox}{width=\textwidth}
\begin{tabular}{l|c|c|c|cc|cc|cc|cc|cc}
\toprule
\multirow{2}{*}{\textbf{Method}} &
\multirow{2}{*}{\textbf{Params (M)}} &
\multirow{2}{*}{\textbf{MACs (G)}} &
\multirow{2}{*}{\textbf{Steps}} &
\multicolumn{2}{c|}{\textbf{COCO (2017)}} &
\multicolumn{2}{c|}{\textbf{MultiGen-20M}} &
\multicolumn{2}{c|}{\textbf{Flickr8k}} &
\multicolumn{2}{c|}{\textbf{CUB-200}} &
\multicolumn{2}{c}{\textbf{Oxford Flowers}} \\
\cmidrule(lr){5-6} \cmidrule(lr){7-8} \cmidrule(lr){9-10} \cmidrule(lr){11-12} \cmidrule(lr){13-14}
 & & & & \textbf{FID$\downarrow$} & \textbf{CLIP$\uparrow$}
 & \textbf{FID$\downarrow$} & \textbf{CLIP$\uparrow$}
 & \textbf{FID$\downarrow$} & \textbf{CLIP$\uparrow$}
 & \textbf{FID$\downarrow$} & \textbf{CLIP$\uparrow$}
 & \textbf{FID$\downarrow$} & \textbf{CLIP$\uparrow$} \\
\midrule

\multirow{2}{*}{SFT}
 & \multirow{2}{*}{610.86} & \multirow{2}{*}{542.40}
 & 12 & 24.95 & 26.07 & 29.94 & 25.81 & 38.07 & 27.55 & 25.58 & 25.95 & 47.17 & 26.37 \\
 & & & 20 & 24.51 & 26.11 & 29.45 & 25.85 & 37.47 & \underline{27.71} & 25.02 & 26.09 & 44.02 & 26.43 \\
\midrule
\multirow{2}{*}{LoRA~\cite{hu2022lora}}
 & \multirow{2}{*}{5.87} & \multirow{2}{*}{547.62}
 & 12 & 26.09 & 25.79 & 31.11 & 25.45 & 38.79 & 27.17 & 26.72 & 25.73 & 48.05 & 26.08 \\
 & & & 20 & 25.90 & 25.82 & 30.87 & 25.47 & 38.46 & 27.33 & 26.32 & 25.81 & 45.10 & 26.12 \\
\midrule
\multirow{2}{*}{AdaLoRA~\cite{zhang2023adaptive}}
 & \multirow{2}{*}{5.87} & \multirow{2}{*}{547.62}
 & 12 & 28.22 & 25.49 & 32.61 & 25.23 & 40.76 & 27.18 & 27.78 & 25.41 & 49.60 & 25.85 \\
 & & & 20 & 27.82 & 25.55 & 32.18 & 25.28 & 40.24 & 27.35 & 27.28 & 25.54 & 46.06 & 25.94 \\
\midrule
\multirow{2}{*}{DiffFit~\cite{xie2023difffit}}
 & \multirow{2}{*}{0.85} & \multirow{2}{*}{542.40}
 & 12 & 27.06 & 25.48 & 32.39 & 25.33 & 39.66 & 27.18 & 28.29 & 25.35 & 49.59 & 25.66 \\
 & & & 20 & 26.81 & 25.52 & 32.11 & 25.37 & 39.30 & 27.26 & 27.93 & 25.45 & 46.50 & 25.72 \\
\midrule
\multirow{2}{*}{DoRA~\cite{liu2024dora}}
 & \multirow{2}{*}{5.45} & \multirow{2}{*}{556.01}
 & 12 & 25.67 & 25.90 & 30.41 & 25.65 & 39.03 & 27.43 & 26.13 & 25.69 & 47.90 & 26.19 \\
 & & & 20 & 25.47 & 25.93 & 30.22 & 25.66 & 38.71 & 27.46 & 25.83 & 25.75 & 45.06 & 26.23 \\
\midrule
\multirow{2}{*}{RandLoRA~\cite{albert2025randlora}}
 & \multirow{2}{*}{5.17} & \multirow{2}{*}{1433.00}
 & 12 & 25.50 & 25.93 & 30.42 & 25.70 & 38.54 & 27.47 & 26.22 & 25.79 & 47.70 & 26.15 \\
 & & & 20 & 25.27 & 25.96 & 30.17 & 25.72 & 38.19 & 27.54 & 25.90 & 25.88 & 44.90 & 26.18 \\
\midrule
\multirow{2}{*}{SaRA~\cite{hu2025high}}
 & \multirow{2}{*}{4.81} & \multirow{2}{*}{542.40}
 & 12 & 27.05 & 25.55 & 31.38 & 25.26 & 39.68 & 27.33 & 26.49 & 25.48 & 48.83 & 25.89 \\
 & & & 20 & 26.78 & 25.61 & 31.04 & 25.31 & 39.24 & 27.40 & 26.21 & 25.61 & 45.51 & 25.97 \\
\midrule
\multirow{2}{*}{DEFT~\cite{deft}}
 & \multirow{2}{*}{5.03} & \multirow{2}{*}{551.33}
 & 12 & 29.43 & 25.00 & 34.27 & 24.82 & 41.03 & 26.69 & 28.83 & 24.95 & 51.84 & 25.76 \\
 & & & 20 & 29.10 & 25.06 & 33.90 & 24.88 & 40.60 & 26.83 & 28.39 & 25.08 & 48.20 & 25.86 \\
\midrule
\multirow{2}{*}{MiSS~\cite{kang2026miss}}
 & \multirow{2}{*}{5.87} & \multirow{2}{*}{547.62}
 & 12 & 25.34 & 25.98 & 30.33 & 25.62 & 38.33 & 27.51 & 26.01 & 25.78 & 47.65 & 26.25 \\
 & & & 20 & 25.15 & 25.99 & 30.12 & 25.64 & 38.01 & 27.57 & 25.70 & 25.84 & 44.75 & 26.27 \\
\midrule
\multirow{2}{*}{FeRA~\cite{yin2026fera}}
 & \multirow{2}{*}{6.97} & \multirow{2}{*}{547.46}
 & 12 & 25.86 & 25.72 & 30.98 & 25.53 & 38.97 & 27.32 & 26.76 & 25.64 & 48.19 & 25.96 \\
 & & & 20 & 25.60 & 25.76 & 30.69 & 25.57 & 38.56 & 27.43 & 26.40 & 25.74 & 45.14 & 26.03 \\
\midrule
\multirow{2}{*}{\textbf{\our{}$_{f=4}$ (ours)}}
 & \multirow{2}{*}{4.71} & \multirow{2}{*}{547.45}
 & 12 & \underline{24.10} & \underline{26.19} & \underline{28.05} & \underline{25.90} & \underline{37.35} & 27.61 & \underline{24.58} & \underline{26.17} & \underline{43.82} & \underline{26.51} \\
 & & & 20 & \textbf{23.78} & \textbf{26.20} & \textbf{27.69} & \textbf{25.91} & \textbf{36.87} & \textbf{27.77} & \textbf{24.16} & \textbf{26.29} & \textbf{40.97} & \textbf{26.58} \\
\bottomrule
\end{tabular}
\end{adjustbox}
\vspace{-4mm}
\end{table*}

The total loss is \vspace{-3mm}
\begin{equation}
\mathcal{L}_{\text{total}} = \mathcal{L}_{\text{diff}} + \lambda_{\text{\ourloss{}}} \cdot \mathcal{L}_{\text{\ourloss{}}},
\label{eq:total_loss}
\end{equation}
with $\mathcal{L}_{\text{diff}}$ from Eq.~\ref{eq:diff_loss} and the text condition $c$ from the T5 encoder of PixArt-$\alpha$. The weight $\lambda_{\text{\ourloss{}}}$ and the depth $m$ are fixed in all experiments (Table~\ref{tab:slam_config}) and were selected on a small set of validation runs (\S~\ref{sec:ablations}).

\section{Experiments}
\label{sec:experiments}

We conducted extensive experiments on diverse datasets and compared the model against recent strong baselines. Training and evaluation details are given in \S~\ref{sec:train_eval}, and further experiments on SANA~\cite{sana} that validate the adapter’s generalization are reported in \S\S~\ref{sec:sd3_experiments} and~\ref{sec:sana_results}.

\noindent\textbf{Datasets.} We conducted experiments on both large-scale and fine-grained image–text datasets to comprehensively evaluate scalability and generative precision. \textit{MultiGen-20M}~\cite{limingcv2024multigen} and \textit{COCO (2017)}~\cite{lin2014coco} were used to test large-scale adaptability. MultiGen-20M models are trained on a 100k-image subset and evaluated on the 5000-image COCO 2017 validation set for cross-dataset generalization, and COCO-trained models on the same validation set. Smaller datasets, including \textit{Flickr8k}~\cite{adityajn105flickr8k}, \textit{CUB-200-2011}~\cite{wah2011cub, attngan2018}, and \textit{Oxford Flowers}~\cite{nilsback2008flowers}, were employed to study fine-grained generative performance such as texture, detail, and caption alignment. These three datasets use a 70/30 train--test split.

\subsection{Results and Discussion}
\label{sec:results}

\noindent\textbf{Baselines and Evaluation Protocol.} We compare \our{} with supervised full finetuning (SFT) and nine parameter-efficient methods, LoRA~\cite{hu2022lora}, AdaLoRA~\cite{zhang2023adaptive}, DiffFit~\cite{xie2023difffit}, DoRA~\cite{liu2024dora}, RandLoRA~\cite{albert2025randlora}, SaRA~\cite{hu2025high}, DEFT~\cite{deft}, MiSS~\cite{kang2026miss} and FeRA~\cite{yin2026fera}, configured to train 4.81 to 6.97M parameters against 4.71M for \our{}$_{f=4}$ (DiffFit trains only biases and scales, 0.85M). Each method finetunes PixArt-$\alpha$ XL/2 at $512\times512$ for 10k steps, three times with different seeds, and we report the mean. We sample one image per validation caption with DPM-Solver and guidance scale 4.5 at 12 and 20 steps, and measure fidelity with FID and text alignment with CLIP Score. The full setup is in \S~\ref{sec:train_eval}.

\noindent\textbf{Quantitative Analysis.}
Table~\ref{tab:main_results} supports four observations. \textit{First}, at 20 steps \our{} is best in FID and CLIP Score on all five datasets, with an average FID of 30.69 against 32.09 for SFT and 32.75 for MiSS, the strongest baseline. \textit{Second}, it is the only parameter-efficient method that surpasses SFT. Every baseline trails SFT in FID throughout, while \our{} lowers it by 1.60\% (Flickr8k) to 6.93\% (Oxford Flowers) with fewer parameters than all baselines but DiffFit. \textit{Third}, the gain lies mainly in fidelity. Its FID margins over SFT (0.60 to 3.05) exceed the run-to-run spread of 0.3, while its CLIP margins (0.06 to 0.20) mostly fall within the spread of 0.15, so text alignment is on par with the strongest methods. \textit{Fourth}, at 12 steps \our{} already beats every method at 20 steps in FID on all five datasets and in CLIP Score on four (Flickr8k, 27.61 vs.\ 27.71). Its FID rises by 2.9\% from 20 to 12 steps, like the other methods (2.3 to 3.3\%), so this lead comes from a lower FID at both budgets, not from a smaller loss with fewer steps.

\begin{figure*}[t]
    \centering
    \includegraphics[width=\linewidth]{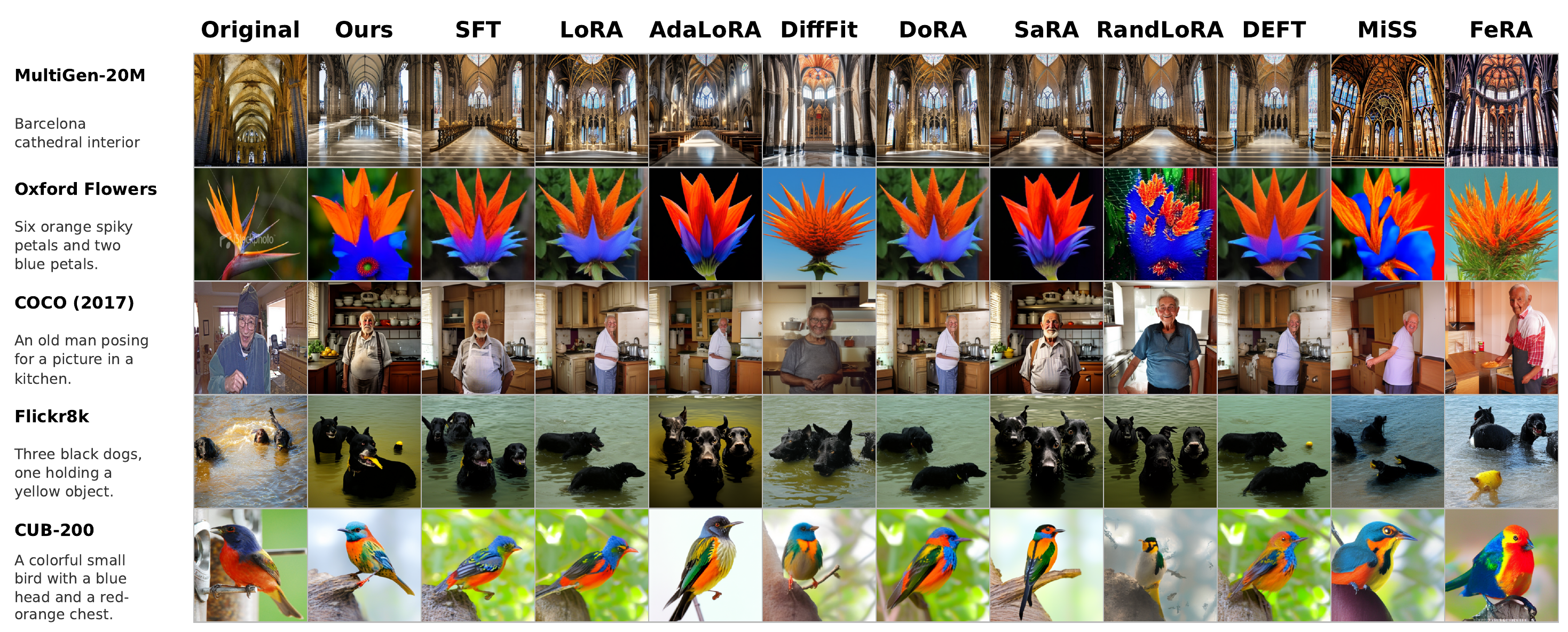}
    \caption{Qualitative comparison at 20 sampling steps. Each row shows a validation caption, its original image and the samples of all methods.}
    \label{fig:qsamples}
    \vspace{-4mm}
\end{figure*}

\noindent\textbf{Qualitative Analysis.}
In Figure~\ref{fig:qsamples}, SFT and the weight-update baselines often converge to nearly the same image, while \our{} follows the caption and the original more closely. On MultiGen-20M, SFT, LoRA, DoRA, SaRA, DEFT and RandLoRA draw almost the same short nave lined with pews, whereas \our{} reproduces the long, centered nave of the original, though in cooler light. On Oxford Flowers, SFT, LoRA, AdaLoRA, DoRA, SaRA and DEFT repeat one flower with a fan of blue spikes, DiffFit and FeRA drop the blue petals and RandLoRA corrupts the flower, while \our{} renders a few large blue petals, closer to the two the caption asks for. On COCO, LoRA, AdaLoRA, DoRA, DEFT and MiSS show the man turned toward the stove, while \our{} shows him facing the camera and posing, as do SFT and SaRA. On Flickr8k, only \our{} shows a dog clearly holding the yellow object in its mouth, while SFT and MiSS show a small yellow speck and DEFT and FeRA leave it floating in the water. On CUB-200, \our{} draws the blue head and red-orange chest, as do SFT, LoRA, DoRA and MiSS, while DEFT and FeRA swap the two colors, SaRA and AdaLoRA miss the blue head, and RandLoRA blurs the bird.

\begin{figure*}[t]
    \centering
    \includegraphics[width=\linewidth]{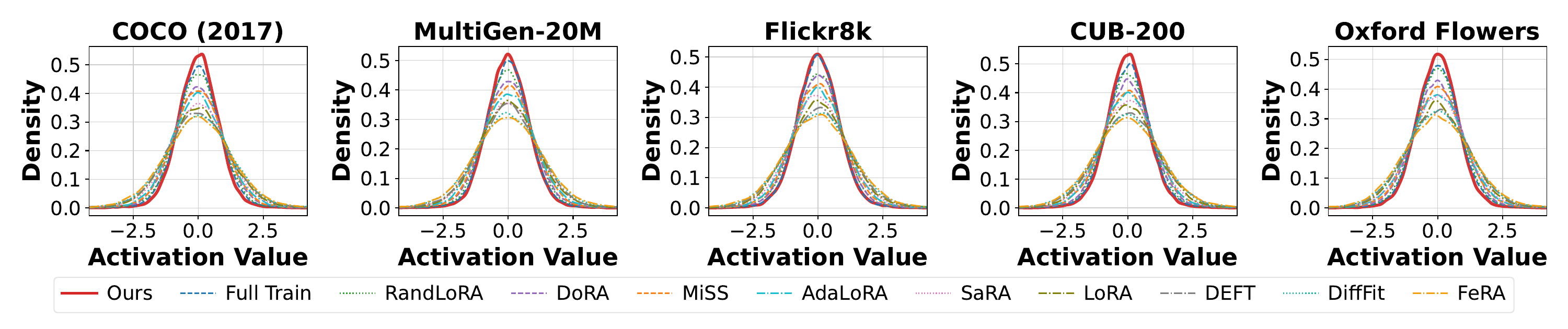}
    \vspace{-8mm}
    \caption{Kernel density estimates of final-layer activations at 20 sampling steps on the five datasets.}
    \label{fig:kde}
    \vspace{-5mm}
\end{figure*}

\begin{figure*}[t]
    \vspace{-4mm}  %
    \centering
    \includegraphics[width=\linewidth]{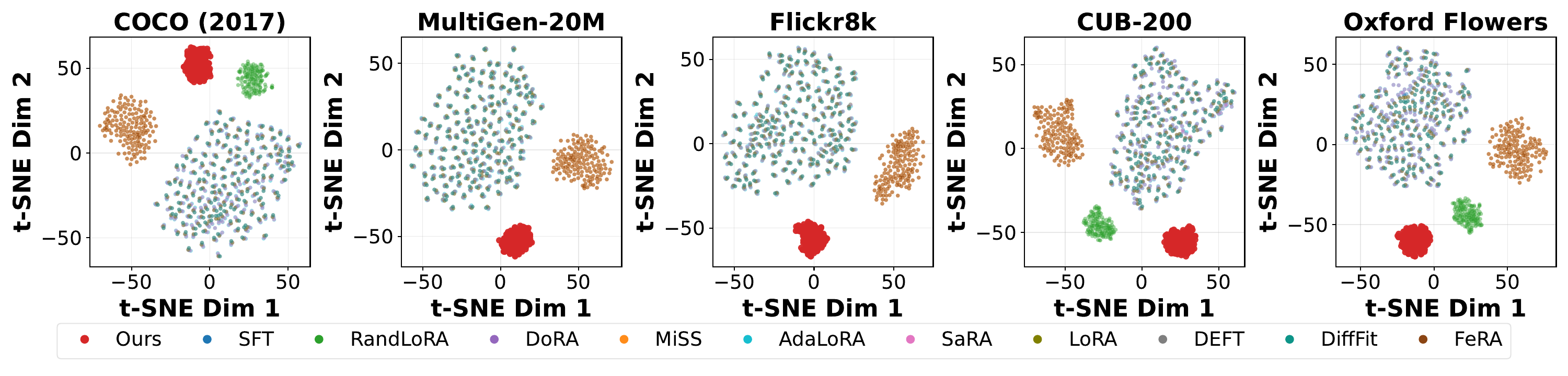}
    \vspace{-5mm}
    \caption{t-SNE of final-block hidden states on the five datasets.}
    \label{fig:tsne}
    \vspace{-5mm}
\end{figure*}

\noindent
\textbf{Latent Representation Analysis.}
In Figures~\ref{fig:kde} and~\ref{fig:tsne}, we visualize the final-layer representations of all methods, as kernel density estimates of their activations and as a joint t-SNE of their final-block hidden states. The KDE curves show that \our{} learns the most compact representation. Computed from the KDE curves, its activation variance is about $0.55\times$ the median baseline on every dataset, so $\operatorname{Var}(\mathbf{z}_{\text{\our{}}}) < \operatorname{Var}(\mathbf{z}_{b})$ for every baseline $b$, with $\mathbf{z}$ the final-layer activations, and SFT, second in FID, is second here too. Across the eleven methods, lower variance tracks lower FID (Spearman $\rho$ of 0.68 to 0.85 per dataset, 0.58 to 0.81 without \our{}). With the best FID and CLIP Score on par, this compactness is associated with better samples, not a collapse. In the t-SNE, SFT, LoRA, AdaLoRA, DoRA, SaRA, DEFT and DiffFit overlap almost point for point, consistent with their similar scenes in Figure~\ref{fig:qsamples}. \our{} forms a separate group on every dataset, as do FeRA on every dataset and RandLoRA on COCO, CUB-200 and Oxford Flowers. We read t-SNE only for grouping, not distances.

\noindent
\textbf{Model Complexity Analysis.}
\our{}$_{f=4}$ trains 4.71M parameters, 0.77\% of the 610.86M of SFT (about $130\times$ fewer). This saves parameters, not compute. One forward pass costs 547.45G MACs, 0.93\% above the backbone (542.40G) and on par with LoRA (547.62G) and FeRA (547.46G).

\noindent
\textbf{Inference Efficiency.}
\ourloss{} trains the late blocks to predict noise through the shared output head (Eq.~\ref{eq:PGL_loss}) without extra decoders. With it, \our{} at 12 steps outperforms SFT at 20 steps in FID on all five datasets, 40\% fewer denoising steps.

\subsection{Ablation Studies}\label{sec:ablations}

Table~\ref{tab:abla} ablates \our{} on Oxford Flowers under the protocol of Table~\ref{tab:main_results}, changing one component of the default configuration at a time. Since the CLIP Scores of all variants differ by at most 0.12, we compare them by FID at 20 steps, and the 12-step results support the same conclusions. Extended ablations are in Table~\ref{tab:abla_supp}.

\noindent\textbf{Placement (P1).} Computing the same module in parallel, from the block input, raises FID from 40.97 to 41.68. Passing the update through the following frozen blocks therefore helps, which supports sequential insertion.

\noindent\textbf{Cross-Token Pathway (M1--M5).} Replacing the memory with a per-token bottleneck MLP of the same width (M1) removes all cross-token interaction and gives the worst variant, 44.91, close to LoRA (45.10). The cross-token memory thus accounts for most of the gain. We match the parameter budget of the other mixers, using Mamba2 with five heads of width 32 (M2) and Gated DeltaNet with key and value widths 96 and 192 and no output gate (M3). The delta rule outperforms the decay-only recurrence of Mamba2 (41.42 vs.\ 42.18). Our changes to the block add a smaller gain, as the Gated DeltaNet block (M3), the causal convolution (M4) and SiLU (M5) trail the default by 0.45, 0.59 and 0.34.

\noindent\textbf{Gradient-Controlled Supervision (L1--L4, B1, B2).} Without the stop-gradient (L1), \ourloss{} pulls the shared head toward the shallower blocks and training becomes unstable, with FID rising to 59.72. Removing \ourloss{} (L2) is the second largest loss, raising FID to 44.72 at 20 steps and 46.94 at 12 steps. A weight of 0.01 (L3) barely helps (44.58 vs.\ 44.72 for L2), and 0.1 (L4) gives 42.42, so we keep $\lambda_{\text{\ourloss{}}}=0.03$. Without \ourloss{} or its stop-gradient, \our{} at 12 steps no longer beats SFT at 20 steps (44.02). \ourloss{} also transfers to other methods. It improves LoRA from 45.10 to 43.42 (B2), still 2.45 behind \our{} at a similar budget, and SFT from 44.02 to 40.58 (B1), slightly ahead of \our{} at 20 steps but behind it at 12 steps (44.31 vs.\ 43.82) with $130\times$ the trainable parameters.

\noindent\textbf{Insertion Factor (F1--F3).} With only three adapters and 2.05M parameters, $f=8$ (F3) still reaches 43.87, below SFT. Denser insertion improves FID up to $f=4$, while $f=2$ and $f=1$ double and quadruple the parameters without further gain (41.49 and 41.35), so $f=4$ gives the best trade-off.

\noindent\textbf{Trainable Set (T1, T2).} Freezing $\mathbf{W}_{\text{patch}}$ and $\mathbf{W}_{\text{head}}$ (T1) raises FID to 42.36, still below every baseline. Giving LoRA the same layers (T2) improves it only from 45.10 to 44.86, so these layers do not explain the gap to the baselines.

\noindent\textbf{LoRA Capacity (LR1--LR4).} Raising the LoRA rank from 4 to 16 (3.35 to 13.42M parameters) lowers FID from 46.55 to 44.62, but rank 32 (26.83M) brings no further gain (44.79). Even with $2.8\times$ to $5.7\times$ the parameters of \our{}, LoRA reaches neither SFT nor \our{}, so capacity alone does not close the gap, which agrees with M1.

\section{Related Work}

Finetuning large-scale diffusion models for downstream tasks requires substantial computational resources~\cite{das2025generative,das2026uncertainty}. Parameter-Efficient Finetuning (PEFT) addresses this by optimizing only a small subset of parameters while freezing the backbone, significantly reducing memory and training costs~\cite{han2024parameter,das2026fspo,das2026muonrt}. Existing PEFT methods are broadly categorized into adapter-based and reparameterization-based approaches~\cite{houlsby2019parameter}. Adapter methods, including T2I-Adapter~\cite{mou2024t2i}, ControlNet~\cite{zhang2023adding}, SUR-Adapter~\cite{zhong2023adapter} and adapters for text-guided and adaptive conditioning~\cite{das2026efficienttextguidedconvolutionaladapter,das2026unityattentionflownetworks}, enable task-specific adaptation through lightweight modules and external conditioning. Reparameterization methods, led by LoRA~\cite{hu2022lora}, further improve efficiency through low-rank weight updates, with variants such as AdaLoRA~\cite{zhang2023adaptive}, DyLoRA~\cite{valipour2023dylora}, DoRA~\cite{liu2024dora}, SaRA~\cite{hu2025high}, RandLoRA~\cite{albert2025randlora}, and MiSS~\cite{kang2026miss} refining rank allocation and parameter optimization. For DiTs specifically, DiffFit~\cite{xie2023difffit} finetunes only bias terms and newly added scaling factors. Most of these methods update each layer in parallel to the frozen weights. \our{} instead revisits the sequential placement of early adapters~\cite{houlsby2019parameter} for DiTs, which we find matches and even surpasses full finetuning performance.

\begin{table}[t]
\centering
\caption{Ablations of \our{} on Oxford Flowers. Each row changes one component of the default configuration (last row). Best in \textbf{bold}, second \underline{underlined}.}
\label{tab:abla}
\footnotesize
\setlength{\tabcolsep}{3pt}
\begin{adjustbox}{width=\linewidth}
\begin{tabular}{llc cc cc}
\toprule
& & & \multicolumn{2}{c}{\textbf{12 steps}} & \multicolumn{2}{c}{\textbf{20 steps}} \\
\cmidrule(lr){4-5} \cmidrule(lr){6-7}
\textbf{ID} & \textbf{Setting} & \textbf{Params (M)} & \textbf{FID}$\downarrow$ & \textbf{CLIP}$\uparrow$ & \textbf{FID}$\downarrow$ & \textbf{CLIP}$\uparrow$ \\
\midrule
\multicolumn{7}{l}{\textit{Placement}} \\
P1 & Parallel & 4.71 & 44.58 & 26.45 & 41.68 & 26.52 \\
\midrule
\multicolumn{7}{l}{\textit{Token mixer}} \\
M1 & Per-token bottleneck MLP & 4.87 & 47.63 & 26.37 & 44.91 & 26.43 \\
M2 & Mamba2 block & 4.75 & 44.94 & 26.42 & 42.18 & 26.51 \\
M3 & Gated DeltaNet block & 4.73 & 44.26 & 26.48 & 41.42 & 26.55 \\
M4 & Ours, causal convolution & 4.71 & 44.41 & 26.46 & 41.56 & 26.53 \\
M5 & Ours, SiLU instead of $\tanh$ & 4.71 & \underline{44.18} & 26.50 & 41.31 & 26.57 \\
\midrule
\multicolumn{7}{l}{\textit{Loss}} \\
L1 & No stop-gradient & 4.71 & 63.48 & 25.56 & 59.72 & 25.69 \\
L2 & $\lambda_{\text{\ourloss{}}}=0$ & 4.71 & 46.94 & 26.38 & 44.72 & 26.44 \\
L3 & $\lambda_{\text{\ourloss{}}}=0.01$ & 4.71 & 46.79 & 26.39 & 44.58 & 26.45 \\
L4 & $\lambda_{\text{\ourloss{}}}=0.1$ & 4.71 & 45.08 & 26.41 & 42.42 & 26.48 \\
\midrule
\multicolumn{7}{l}{\textit{Insertion $f$}} \\
F1 & $f=1$ (28 adapters) & 18.66 & 44.21 & 26.49 & 41.35 & 26.56 \\
F2 & $f=2$ (14 adapters) & 9.36 & 44.32 & 26.47 & 41.49 & 26.54 \\
F3 & $f=8$ (3 adapters) & 2.05 & 46.29 & 26.40 & 43.87 & 26.47 \\
\midrule
\multicolumn{7}{l}{\textit{Trainable set}} \\
T1 & Adapters only & 4.65 & 44.88 & 26.43 & 42.36 & 26.49 \\
T2 & LoRA + $\mathbf{W}_{\text{patch}}$ + $\mathbf{W}_{\text{head}}$ & 5.93 & 47.61 & 26.10 & 44.86 & 26.14 \\
\midrule
\multicolumn{7}{l}{\textit{LoRA rank sweep (block linears, $\alpha{=}r$)}} \\
LR1 & LoRA $r{=}4$ & 3.35 & 49.35 & 26.02 & 46.55 & 26.06 \\
LR2 & LoRA $r{=}7$ (Table~\ref{tab:main_results}) & 5.87 & 48.05 & 26.08 & 45.10 & 26.12 \\
LR3 & LoRA $r{=}16$ & 13.42 & 47.48 & 26.24 & 44.62 & 26.28 \\
LR4 & LoRA $r{=}32$ & 26.83 & 47.66 & 26.15 & 44.79 & 26.21 \\
\midrule
\multicolumn{7}{l}{\textit{\ourloss{} on other methods}} \\
B1 & SFT + \ourloss{} & 610.86 & 44.31 & \textbf{26.52} & \textbf{40.58} & \textbf{26.60} \\
B2 & LoRA ($r{=}7$) + \ourloss{} & 5.87 & 45.92 & 26.31 & 43.42 & 26.35 \\
\midrule
 & \textbf{\our{}$_{f=4}$ (ours)} & 4.71 & \textbf{43.82} & \underline{26.51} & \underline{40.97} & \underline{26.58} \\
\bottomrule
\end{tabular}
\end{adjustbox}
\vspace{-6mm}  %
\end{table}

Transformers incur quadratic self-attention cost, limiting long-sequence efficiency. Linear transformers~\cite{katharopoulos2020transformers} address this through kernelized attention, while structured State Space Models (SSMs) achieve linear complexity via recurrence--convolution duality. S4~\cite{gu2021efficiently} enabled efficient long-range modeling but relied on static parameters, limiting expressiveness~\cite{gu2024mamba}. Mamba~\cite{gu2024mamba} introduced input-dependent selective SSMs for improved contextual modeling, and Mamba2~\cite{dao2024transformers} restored State Space Duality (SSD), unifying recurrent computation and masked attention. Building on SSD and the Delta rule~\cite{deltarule}, Gated DeltaNet~\cite{gdeltanet} integrates adaptive memory with linear token mixing through gated updates.

Despite their ability to model long-range dependencies~\cite{peebles2023scalable}, DiTs remain expensive to finetune. Linear-complexity models such as Mamba~\cite{gu2024mamba}, Mamba2~\cite{dao2024transformers}, and Gated DeltaNet~\cite{gdeltanet} alleviate quadratic attention costs but have seen limited exploration for parameter-efficient DiT adaptation. Rather than introducing architectural redesigns, our \our{} block streamlines Gated DeltaNet into a lightweight gated delta module for parameter-efficient finetuning, as illustrated in Figure~\ref{fig:block_comparison}.

\section{Conclusion}

We presented \textit{\our{}}, an efficient finetuning framework for DiT-based T2I models. Rather than parallel low-rank updates, \our{} reintroduces sequential adapters with a Gated Delta Rule memory that corrects features across tokens. The proposed \textit{\ourlossform{} (\ourloss{})} applies the same error correction across depth by reading the late blocks through the fixed output head. Together, they achieve high-fidelity image synthesis while reducing inference steps by up to 40\%, and our ablations show that the cross-token memory and \ourloss{} with its stop-gradient account for most of the gain. Experiments on five datasets show that \our{} outperforms nine parameter-efficient baselines and full finetuning in FID and CLIP Score while requires only only 0.77\% of the backbone's parameters. This makes \our{} a scalable, parameter-efficient solution for DiT adaptation.

\section*{LLM Usage Statement}
We used large language models only to refine the writing of this paper, such as grammar, wording and readability. They did not contribute to the research ideas, the method, the experiments or the analysis of the results. However, LLM helps in code writing and organizing the module. The authors take full responsibility for all content of this paper.

{
    \small
    \bibliographystyle{ieeenat_fullname}
    \bibliography{main}

\begin{thebibliography}{49}
\providecommand{\natexlab}[1]{#1}
\providecommand{\url}[1]{\texttt{#1}}
\expandafter\ifx\csname urlstyle\endcsname\relax
  \providecommand{\doi}[1]{doi: #1}\else
  \providecommand{\doi}{doi: \begingroup \urlstyle{rm}\Url}\fi

\bibitem[Albert et~al.(2025)Albert, Zhang, Saratchandran, Rodriguez-Opazo, van~den Hengel, and Abbasnejad]{albert2025randlora}
Paul Albert, Frederic~Z. Zhang, Hemanth Saratchandran, Cristian Rodriguez-Opazo, Anton van~den Hengel, and Ehsan Abbasnejad.
\newblock {RandLoRA}: Full rank parameter-efficient fine-tuning of large models.
\newblock In \emph{International Conference on Learning Representations (ICLR)}, 2025.

\bibitem[Chen et~al.(2023)Chen, Yu, Ge, Yao, Xie, Wu, Wang, Kwok, Luo, Lu, et~al.]{chen2023pixart}
Junsong Chen, Jincheng Yu, Chongjian Ge, Lewei Yao, Enze Xie, Yue Wu, Zhongdao Wang, James Kwok, Ping Luo, Huchuan Lu, et~al.
\newblock Pixart-$\alpha$: Fast training of diffusion transformer for photorealistic text-to-image synthesis.
\newblock \emph{arXiv preprint arXiv:2310.00426}, 2023.

\bibitem[Croitoru et~al.(2023)Croitoru, Hondru, Ionescu, and Shah]{croitoru2023diffusion}
Florinel-Alin Croitoru, Vlad Hondru, Radu~Tudor Ionescu, and Mubarak Shah.
\newblock Diffusion models in vision: A survey.
\newblock \emph{IEEE transactions on pattern analysis and machine intelligence}, 45\penalty0 (9):\penalty0 10850--10869, 2023.

\bibitem[Dao and Gu(2024)]{dao2024transformers}
Tri Dao and Albert Gu.
\newblock Transformers are ssms: Generalized models and efficient algorithms through structured state space duality.
\newblock In \emph{International Conference on Machine Learning}, pages 10041--10071. PMLR, 2024.

\bibitem[Das et~al.(2025)Das, Mahto, Wang, Jamali, Singh, and Roy]{das2025generative}
Aryan Das, Rajul Mahto, Wentao Wang, Ali Jamali, Pravendra Singh, and Swalpa~Kumar Roy.
\newblock A generative framework for detection and classification of plant leaf disease using diffusion network.
\newblock \emph{Applied Soft Computing}, 177:\penalty0 113152, 2025.

\bibitem[Das et~al.(2026{\natexlab{a}})Das, Bhattacharya, and Verma]{das2026fspo}
Aryan Das, Arnab Bhattacharya, and Vinay~Kumar Verma.
\newblock Function-space temporal self-distillation for policy optimization.
\newblock \emph{arXiv preprint arXiv:2610.19687}, 2026{\natexlab{a}}.

\bibitem[Das et~al.(2026{\natexlab{b}})Das, Biswas, Abdar, and Verma]{das2026unityattentionflownetworks}
Aryan Das, Koushik Biswas, Moloud Abdar, and Vinay~Kumar Verma.
\newblock {UNITY}: Attention flow networks for adaptive conditioning in diffusion.
\newblock \emph{arXiv preprint arXiv:2606.20971}, 2026{\natexlab{b}}.

\bibitem[Das et~al.(2026{\natexlab{c}})Das, Biswas, Roy, Patro, and Verma]{das2026efficienttextguidedconvolutionaladapter}
Aryan Das, Koushik Biswas, Swalpa~Kumar Roy, Badri~Narayana Patro, and Vinay~Kumar Verma.
\newblock Efficient text-guided convolutional adapter for the diffusion model.
\newblock In \emph{Proceedings of the IEEE/CVF Winter Conference on Applications of Computer Vision (WACV)}, 2026{\natexlab{c}}.

\bibitem[Das et~al.(2026{\natexlab{d}})Das, Dey, Biswas, Roy, Abdar, Bhattacharya, and Verma]{das2026saldselfreferencedadvantagelearning}
Aryan Das, Surjo Dey, Koushik Biswas, Swalpa~Kumar Roy, Moloud Abdar, Arnab Bhattacharya, and Vinay~Kumar Verma.
\newblock {SALD}: Self-referenced advantage learning for diffusion models.
\newblock \emph{arXiv preprint arXiv:2610.01496}, 2026{\natexlab{d}}.

\bibitem[Das et~al.(2026{\natexlab{e}})Das, Rachamalla, Biswas, Roy, and Verma]{das2026uncertainty}
Aryan Das, Tanishq Rachamalla, Koushik Biswas, Swalpa~Kumar Roy, and Vinay~Kumar Verma.
\newblock Uncertainty-aware vision-language segmentation for medical imaging.
\newblock In \emph{Proceedings of the IEEE/CVF Winter Conference on Applications of Computer Vision (WACV)}, pages 8490--8499, 2026{\natexlab{e}}.

\bibitem[Das et~al.(2026{\natexlab{f}})Das, Verma, and Mishra]{das2026muonrt}
Aryan Das, Vinay~Kumar Verma, and Aakansha Mishra.
\newblock {MUON-RT}: Reusing the teacher's trajectory for momentum-free {Muon} for {LLM} self-distillation.
\newblock \emph{arXiv preprint arXiv:2610.41104}, 2026{\natexlab{f}}.

\bibitem[Gu and Dao(2024)]{gu2024mamba}
Albert Gu and Tri Dao.
\newblock Mamba: Linear-time sequence modeling with selective state spaces.
\newblock In \emph{First conference on language modeling}, 2024.

\bibitem[Gu et~al.(2021)Gu, Goel, and R{\'e}]{gu2021efficiently}
Albert Gu, Karan Goel, and Christopher R{\'e}.
\newblock Efficiently modeling long sequences with structured state spaces.
\newblock \emph{arXiv preprint arXiv:2111.00396}, 2021.

\bibitem[Han et~al.(2024)Han, Gao, Liu, Zhang, and Zhang]{han2024parameter}
Zeyu Han, Chao Gao, Jinyang Liu, Jeff Zhang, and Sai~Qian Zhang.
\newblock Parameter-efficient fine-tuning for large models: A comprehensive survey.
\newblock \emph{arXiv preprint arXiv:2403.14608}, 2024.

\bibitem[Hessel et~al.(2021)Hessel, Holtzman, Forbes, Le~Bras, and Choi]{hessel2021clipscore}
Jack Hessel, Ari Holtzman, Maxwell Forbes, Ronan Le~Bras, and Yejin Choi.
\newblock Clipscore: A reference-free evaluation metric for image captioning.
\newblock In \emph{Proceedings of the 2021 Conference on Empirical Methods in Natural Language Processing (EMNLP)}, 2021.

\bibitem[Heusel et~al.(2017)Heusel, Ramsauer, Unterthiner, Nessler, and Hochreiter]{heusel2017fid}
Martin Heusel, Hubert Ramsauer, Thomas Unterthiner, Bernhard Nessler, and Sepp Hochreiter.
\newblock Gans trained by a two time-scale update rule converge to a local nash equilibrium.
\newblock In \emph{Advances in Neural Information Processing Systems (NeurIPS)}, 2017.

\bibitem[Ho et~al.(2020)Ho, Jain, and Abbeel]{ho2020denoising}
Jonathan Ho, Ajay Jain, and Pieter Abbeel.
\newblock Denoising diffusion probabilistic models.
\newblock \emph{Advances in neural information processing systems}, 33:\penalty0 6840--6851, 2020.

\bibitem[Houlsby et~al.(2019)Houlsby, Giurgiu, Jastrzebski, Morrone, De~Laroussilhe, Gesmundo, Attariyan, and Gelly]{houlsby2019parameter}
Neil Houlsby, Andrei Giurgiu, Stanislaw Jastrzebski, Bruna Morrone, Quentin De~Laroussilhe, Andrea Gesmundo, Mona Attariyan, and Sylvain Gelly.
\newblock Parameter-efficient transfer learning for nlp.
\newblock In \emph{International conference on machine learning}, pages 2790--2799. PMLR, 2019.

\bibitem[Hu et~al.(2022)Hu, Shen, Wallis, Allen-Zhu, Li, Wang, Wang, and Chen]{hu2022lora}
Edward~J. Hu, Yelong Shen, Phillip Wallis, Zeyuan Allen-Zhu, Yuanzhi Li, Shean Wang, Lu Wang, and Weizhu Chen.
\newblock {LoRA}: Low-rank adaptation of large language models.
\newblock In \emph{International Conference on Learning Representations (ICLR)}, 2022.

\bibitem[Hu et~al.(2025)Hu, Zhang, Yi, Huang, Wang, and Ma]{hu2025high}
Teng Hu, Jiangning Zhang, Ran Yi, Hongrui Huang, Yabiao Wang, and Lizhuang Ma.
\newblock High-efficient diffusion model fine-tuning with progressive sparse low-rank adaptation.
\newblock In \emph{International Conference on Learning Representations (ICLR)}, 2025.

\bibitem[Jain(2021)]{adityajn105flickr8k}
Aditya Jain.
\newblock Flickr8k dataset.
\newblock \url{https://www.kaggle.com/datasets/adityajn105/flickr8k/data}, 2021.

\bibitem[Jastrz{\k{e}}bski et~al.(2018)Jastrz{\k{e}}bski, Arpit, Ballas, Verma, Che, and Bengio]{jastrzebski2018residual}
Stanis{\l}aw Jastrz{\k{e}}bski, Devansh Arpit, Nicolas Ballas, Vikas Verma, Tong Che, and Yoshua Bengio.
\newblock Residual connections encourage iterative inference.
\newblock In \emph{International Conference on Learning Representations (ICLR)}, 2018.

\bibitem[Kang and Yin(2026)]{kang2026miss}
Jiale Kang and Qingyu Yin.
\newblock {MiSS}: Revisiting the trade-off in {LoRA} with an efficient shard-sharing structure.
\newblock In \emph{International Conference on Learning Representations (ICLR)}, 2026.

\bibitem[Katharopoulos et~al.(2020)Katharopoulos, Vyas, Pappas, and Fleuret]{katharopoulos2020transformers}
Angelos Katharopoulos, Apoorv Vyas, Nikolaos Pappas, and Fran{\c{c}}ois Fleuret.
\newblock Transformers are rnns: Fast autoregressive transformers with linear attention.
\newblock In \emph{International conference on machine learning}, pages 5156--5165. PMLR, 2020.

\bibitem[Kumar et~al.(2025)Kumar, Anwer, Khan, Khan, Laptev, and Cholakkal]{deft}
Komal Kumar, Rao Anwer, Fahad~Shahbaz Khan, Salman Khan, Ivan Laptev, and Hisham Cholakkal.
\newblock {DEFT}: Decompositional efficient fine-tuning for text-to-image models.
\newblock In \emph{Advances in Neural Information Processing Systems (NeurIPS)}, pages 102009--102035, 2025.

\bibitem[Labs(2024)]{blackforestlabs2024flux}
Black~Forest Labs.
\newblock Flux.
\newblock \url{https://github.com/black-forest-labs/flux}, 2024.

\bibitem[Lee et~al.(2015)Lee, Xie, Gallagher, Zhang, and Tu]{lee2015deeply}
Chen-Yu Lee, Saining Xie, Patrick Gallagher, Zhengyou Zhang, and Zhuowen Tu.
\newblock Deeply-supervised nets.
\newblock In \emph{Proceedings of the Eighteenth International Conference on Artificial Intelligence and Statistics (AISTATS)}, pages 562--570, 2015.

\bibitem[Li et~al.(2024)Li, Zhang, and Zhao]{limingcv2024multigen}
Ming Li, Han Zhang, and Rui Zhao.
\newblock Multigen-20m: A large-scale text-image dataset for multimodal generation.
\newblock \url{https://huggingface.co/datasets/limingcv/MultiGen-20M_train}, 2024.

\bibitem[Lin et~al.(2014)Lin, Maire, Belongie, Hays, Perona, Ramanan, Dollár, and Zitnick]{lin2014coco}
Tsung-Yi Lin, Michael Maire, Serge Belongie, James Hays, Pietro Perona, Deva Ramanan, Piotr Dollár, and C~Lawrence Zitnick.
\newblock Microsoft coco: Common objects in context.
\newblock In \emph{European Conference on Computer Vision (ECCV)}, 2014.

\bibitem[Liu et~al.(2024)Liu, Wang, Yin, Molchanov, Wang, Cheng, and Chen]{liu2024dora}
Shih-Yang Liu, Chien-Yi Wang, Hongxu Yin, Pavlo Molchanov, Yu-Chiang~Frank Wang, Kwang-Ting Cheng, and Min-Hung Chen.
\newblock {DoRA}: Weight-decomposed low-rank adaptation.
\newblock In \emph{Proceedings of the 41st International Conference on Machine Learning (ICML)}, 2024.

\bibitem[Lu et~al.(2023)Lu, Tunanyan, Wang, Navasardyan, Wang, and Shi]{lu2023specialist}
Haoming Lu, Hazarapet Tunanyan, Kai Wang, Shant Navasardyan, Zhangyang Wang, and Humphrey Shi.
\newblock Specialist diffusion: Plug-and-play sample-efficient fine-tuning of text-to-image diffusion models to learn any unseen style.
\newblock In \emph{Proceedings of the IEEE/CVF Conference on Computer Vision and Pattern Recognition}, pages 14267--14276, 2023.

\bibitem[Mou et~al.(2024)Mou, Wang, Xie, Wu, Zhang, Qi, and Shan]{mou2024t2i}
Chong Mou, Xintao Wang, Liangbin Xie, Yanze Wu, Jian Zhang, Zhongang Qi, and Ying Shan.
\newblock T2i-adapter: Learning adapters to dig out more controllable ability for text-to-image diffusion models.
\newblock In \emph{Proceedings of the AAAI conference on artificial intelligence}, pages 4296--4304, 2024.

\bibitem[Nilsback and Zisserman(2008)]{nilsback2008flowers}
Maria-Elena Nilsback and Andrew Zisserman.
\newblock Automated flower classification over a large number of classes.
\newblock In \emph{Indian Conference on Computer Vision, Graphics and Image Processing (ICVGIP)}, 2008.

\bibitem[Peebles and Xie(2023)]{peebles2023scalable}
William Peebles and Saining Xie.
\newblock Scalable diffusion models with transformers.
\newblock In \emph{Proceedings of the IEEE/CVF international conference on computer vision}, pages 4195--4205, 2023.

\bibitem[Reed et~al.(2016)Reed, Akata, Yan, Logeswaran, Schiele, and Lee]{reed2016generative}
Scott Reed, Zeynep Akata, Xinchen Yan, Lajanugen Logeswaran, Bernt Schiele, and Honglak Lee.
\newblock Generative adversarial text to image synthesis.
\newblock In \emph{International conference on machine learning}, pages 1060--1069. Pmlr, 2016.

\bibitem[Rombach et~al.(2022)Rombach, Blattmann, Lorenz, Esser, and Ommer]{rombach2022high}
Robin Rombach, Andreas Blattmann, Dominik Lorenz, Patrick Esser, and Björn Ommer.
\newblock High-resolution image synthesis with latent diffusion models.
\newblock \emph{Proceedings of the IEEE/CVF Conference on Computer Vision and Pattern Recognition (CVPR)}, 2022.

\bibitem[Valipour et~al.(2023)Valipour, Rezagholizadeh, Kobyzev, and Ghodsi]{valipour2023dylora}
Mojtaba Valipour, Mehdi Rezagholizadeh, Ivan Kobyzev, and Ali Ghodsi.
\newblock Dylora: Parameter-efficient tuning of pre-trained models using dynamic search-free low-rank adaptation.
\newblock In \emph{Proceedings of the 17th Conference of the European Chapter of the Association for Computational Linguistics}, pages 3274--3287, 2023.

\bibitem[Wah et~al.(2011)Wah, Branson, Welinder, Perona, and Belongie]{wah2011cub}
Catherine Wah, Steve Branson, Peter Welinder, Pietro Perona, and Serge Belongie.
\newblock The caltech-ucsd birds-200-2011 dataset.
\newblock 2011.

\bibitem[Wu and Lu(2024)]{10959379}
Yao Wu and Yifan Lu.
\newblock Automode: The automatic lora based on stable diffusion.
\newblock In \emph{2024 IEEE 8th International Conference on Vision, Image and Signal Processing (ICVISP)}, pages 1--5, 2024.

\bibitem[Xia et~al.(2025)Xia, Sun, Sun, and Li]{xia2025draglora}
Siwei Xia, Li Sun, Tiantian Sun, and Qingli Li.
\newblock Draglora: Online optimization of lora adapters for drag-based image editing in diffusion model.
\newblock \emph{arXiv preprint arXiv:2505.12427}, 2025.

\bibitem[Xie et~al.(2023)Xie, Yao, Shi, Liu, Zhou, Liu, Li, and Li]{xie2023difffit}
Enze Xie, Lewei Yao, Han Shi, Zhili Liu, Daquan Zhou, Zhaoqiang Liu, Jiawei Li, and Zhenguo Li.
\newblock {DiffFit}: Unlocking transferability of large diffusion models via simple parameter-efficient fine-tuning.
\newblock In \emph{Proceedings of the IEEE/CVF International Conference on Computer Vision (ICCV)}, pages 4230--4239, 2023.

\bibitem[Xie et~al.(2024)Xie, Chen, Chen, Cai, Tang, Lin, Zhang, Li, Zhu, Lu, and Han]{sana}
Enze Xie, Junsong Chen, Junyu Chen, Han Cai, Haotian Tang, Yujun Lin, Zhekai Zhang, Muyang Li, Ligeng Zhu, Yao Lu, and Song Han.
\newblock Sana: Efficient high-resolution image synthesis with linear diffusion transformer, 2024.

\bibitem[Xu et~al.(2018)Xu, Zhang, Huang, Zhang, Gan, Huang, and He]{attngan2018}
Tao Xu, Pengchuan Zhang, Qiuyuan Huang, Han Zhang, Zhe Gan, Xiaolei Huang, and Xiaodong He.
\newblock Attngan: Fine-grained text to image generation with attentional generative adversarial networks.
\newblock In \emph{Proceedings of the IEEE conference on computer vision and pattern recognition}, pages 1316--1324, 2018.

\bibitem[Yang et~al.(2024)Yang, Wang, Zhang, Shen, and Kim]{deltarule}
Songlin Yang, Bailin Wang, Yu Zhang, Yikang Shen, and Yoon Kim.
\newblock Parallelizing linear transformers with the delta rule over sequence length.
\newblock In \emph{Proceedings of the 38th International Conference on Neural Information Processing Systems}, Red Hook, NY, USA, 2024. Curran Associates Inc.

\bibitem[Yang et~al.(2025)Yang, Kautz, and Hatamizadeh]{gdeltanet}
Songlin Yang, Jan Kautz, and Ali Hatamizadeh.
\newblock Gated delta networks: Improving mamba2 with delta rule.
\newblock In \emph{The Thirteenth International Conference on Learning Representations}, 2025.

\bibitem[Yin et~al.(2026)Yin, Hu, Zhou, Jiang, Liao, Zhu, Zhang, Tai, Wang, and Yan]{yin2026fera}
Bo Yin, Xiaobin Hu, Xingyu Zhou, Peng-Tao Jiang, Yue Liao, Junwei Zhu, Jiangning Zhang, Ying Tai, Chengjie Wang, and Shuicheng Yan.
\newblock {FeRA}: Frequency-energy constrained routing for effective diffusion adaptation fine-tuning.
\newblock In \emph{Proceedings of the 43rd International Conference on Machine Learning (ICML)}, 2026.

\bibitem[Zhang et~al.(2023{\natexlab{a}})Zhang, Rao, and Agrawala]{zhang2023adding}
Lvmin Zhang, Anyi Rao, and Maneesh Agrawala.
\newblock Adding conditional control to text-to-image diffusion models.
\newblock In \emph{Proceedings of the IEEE/CVF international conference on computer vision}, pages 3836--3847, 2023{\natexlab{a}}.

\bibitem[Zhang et~al.(2023{\natexlab{b}})Zhang, Chen, Bukharin, He, Cheng, Chen, and Zhao]{zhang2023adaptive}
Qingru Zhang, Minshuo Chen, Alexander Bukharin, Pengcheng He, Yu Cheng, Weizhu Chen, and Tuo Zhao.
\newblock Adaptive budget allocation for parameter-efficient fine-tuning.
\newblock In \emph{International Conference on Learning Representations (ICLR)}, 2023{\natexlab{b}}.

\bibitem[Zhong et~al.(2023)Zhong, Huang, Wen, Qin, and Lin]{zhong2023adapter}
Shanshan Zhong, Zhongzhan Huang, Weushao Wen, Jinghui Qin, and Liang Lin.
\newblock Sur-adapter: Enhancing text-to-image pre-trained diffusion models with large language models.
\newblock In \emph{Proceedings of the 31st ACM International Conference on Multimedia}, pages 567--578, 2023.

\end{thebibliography}
}

\twocolumn[{\centering{\Large\bfseries Appendix\par}\vspace{1.5em}}]
\appendix

\section{Experimental Details and Extended Experiments}
\label{sec:appendix}

The appendix gives the full experimental setup (\S\ref{sec:train_eval}, \S\ref{sec:configs}), extended ablations (\S\ref{sec:abla_supp}) and experiments on the SANA backbone (\S\S\ref{sec:sd3_experiments} and~\ref{sec:sana_results}).

\subsection{Training and Evaluation}
\label{sec:train_eval}

\begin{table}[!b]
\centering
\caption{Protocol shared by all methods.}
\label{tab:protocol}
\footnotesize
\setlength{\tabcolsep}{3pt}
\renewcommand{\arraystretch}{1.08}
\begin{tabularx}{\linewidth}{@{}l >{\raggedright\arraybackslash}X@{}}
\toprule
\multicolumn{2}{@{}l}{\textit{Training}} \\
Backbone & PixArt-$\alpha$ XL/2, $512\times512$, 610.86M parameters \\
Schedule & 10k steps, batch size 2 \\
Optimizer & AdamW, weight decay 0.01, constant LR, no warmup \\
LR & $1\times10^{-4}$, SFT $1\times10^{-6}$ (higher LRs diverge) \\
Precision & BF16 mixed precision, gradient clipping at norm 1.0 \\
Runs & 3 seeds per method and dataset, 1 GPU each, scores are the mean of the 3 runs \\
\midrule
\multicolumn{2}{@{}l}{\textit{Evaluation}} \\
Sampling & DPM-Solver, 12 and 20 steps, guidance scale 4.5 \\
Noise & same initial noise for all methods within a seed \\
Images & 1 per test caption, full test set \\
Metrics & FID (Inception-v3, 2048-d), CLIP Score (ViT-L/14) \\
\midrule
\multicolumn{2}{@{}l}{\textit{Data}} \\
Splits & Flickr8k, CUB-200, Oxford Flowers 70/30 train and test. COCO and MultiGen-20M (100k subset) tested on COCO 2017 val. \\
\bottomrule
\end{tabularx}
\end{table}

Table~\ref{tab:protocol} gives the protocol shared by all methods. Each method is trained 3 times on each dataset with different seeds, and every reported score is the mean over these runs. Within a seed, all methods sample from the same initial noise, so they differ only in their weights. SFT uses a learning rate of $1\times10^{-6}$ because higher rates made its training diverge, and all other methods use $1\times10^{-4}$. The test sets of Flickr8k, CUB-200 and Oxford Flowers hold 2,428, 3,537 and 2,457 images respectively, and models trained on COCO and MultiGen-20M are evaluated on the 5000 images of the COCO 2017 validation set. FID~\cite{heusel2017fid} is computed once from the statistics of all generated images, and CLIP Score~\cite{hessel2021clipscore} uses CLIP ViT-L/14.

\subsection{Method Configurations}
\label{sec:configs}

\begin{table}[t]
\centering
\caption{Method settings and trainable parameters. Block linears are the 280 linear layers of the transformer blocks. The backbone is frozen for every method except SFT.}
\label{tab:adapter_configs}
\footnotesize
\setlength{\tabcolsep}{3pt}
\renewcommand{\arraystretch}{1.08}
\begin{tabularx}{\linewidth}{@{}l >{\raggedright\arraybackslash}X r@{}}
\toprule
\textbf{Method} & \textbf{Setting} & \textbf{Params (M)} \\
\midrule
SFT & all weights & 610.86 \\
\midrule
\multicolumn{3}{@{}l}{\textit{Low-rank updates of the block linears}} \\
LoRA~\cite{hu2022lora} & $r=7$ & 5.87 \\
AdaLoRA~\cite{zhang2023adaptive} & target rank 5, initial rank 7 & 5.87 \\
DoRA~\cite{liu2024dora} & $r=6$ & 5.45 \\
RandLoRA~\cite{albert2025randlora} & $r=80$ & 5.17 \\
DEFT~\cite{deft} & $r=6$ & 5.03 \\
MiSS~\cite{kang2026miss} & $r=14$ & 5.87 \\
\midrule
\multicolumn{3}{@{}l}{\textit{Other parameter-efficient methods}} \\
DiffFit~\cite{xie2023difffit} & biases and channel scales & 0.85 \\
SaRA~\cite{hu2025high} & weights with $|w| < 3.4\times10^{-4}$ & 4.81 \\
FeRA~\cite{yin2026fera} & 3 rank-6 experts on attention $q,k,v$ & 6.97 \\
\midrule
\textbf{\our{}$_{f=4}$} & 7 modules, $\mathbf{W}_{\text{patch}}$, $\mathbf{W}_{\text{head}}$ (Table~\ref{tab:slam_config}) & \textbf{4.71} \\
\bottomrule
\end{tabularx}
\end{table}
\begin{table}[t]
\centering
\caption{Configuration of \our{}$_{f=4}$ in the notation of \S\ref{sec:methodology}.}
\label{tab:slam_config}
\footnotesize
\setlength{\tabcolsep}{3pt}
\renewcommand{\arraystretch}{1.08}
\begin{tabularx}{\linewidth}{@{}l >{\raggedright\arraybackslash}X@{}}
\toprule
Insertion & after blocks $4, 8, \dots, 28$ ($f=4$), 7 modules \\
Width & $d=1152$, $d'=192$, $d_k=96$, $d_v=192$ \\
Convolution & depthwise on $q$ and $k$, $\kappa=4$, then $\tanh$ \\
Initialization & $\mathbf{W}_{\text{out}}=\mathbf{0}$, $e^{\gamma} \sim \mathcal{U}(0,16)$, $\text{softplus}(\delta) \sim \mathcal{U}(0.001, 0.1)$ \\
\ourloss{} & blocks 21 to 27 ($m=7$), $w_i = 1/(n-i+1)$, $\lambda_{\text{\ourloss{}}}=0.03$ \\
Trainable & $7 \times 664{,}514$ (modules) $+ 56{,}480$ ($\mathbf{W}_{\text{patch}}$, $\mathbf{W}_{\text{head}}$) $=$ 4,708,078 \\
\bottomrule
\end{tabularx}
\end{table}

Table~\ref{tab:adapter_configs} lists the setting of every method. The ranks of the baselines are set so that they train 4.81 to 6.97M parameters, close to the 4.71M of \our{}, and DiffFit, which trains only biases and scales, has 0.85M. Table~\ref{tab:slam_config} gives the configuration of \our{}, including the initialization of the gates and the settings of \ourloss{}.
\subsection{Extended Ablations}
\label{sec:abla_supp}

\begin{table}[t]
\centering
\caption{Variants of Table~\ref{tab:abla}. Each \our{} variant changes one setting of the default ($f=4$, $d'=192$, $\kappa=4$, \ourloss{} with $m=7$ and $\lambda_{\text{\ourloss{}}}=0.03$) and keeps the rest. Parameters are given in Table~\ref{tab:abla}.}
\label{tab:abla_variants}
\footnotesize
\setlength{\tabcolsep}{3pt}
\renewcommand{\arraystretch}{1.08}
\begin{tabularx}{\linewidth}{@{}l >{\raggedright\arraybackslash}X@{}}
\toprule
\textbf{ID} & \textbf{Variant} \\
\midrule
P1 & same module computed in parallel, from the block input \\
M1 & per-token bottleneck MLP of width $d'$, no cross-token interaction \\
M2 & Mamba2 block, 5 heads of width 32 \\
M3 & Gated DeltaNet block, key and value widths 96 and 192, no output gate \\
M4, M5 & \our{} with a causal convolution (M4) or SiLU instead of $\tanh$ (M5) \\
L1 & \ourloss{} without the stop-gradient on the output head \\
L2 to L4 & $\lambda_{\text{\ourloss{}}} = 0$, $0.01$, $0.1$ \\
F1 to F3 & $f = 1$, $2$, $8$ (28, 14 and 3 modules) \\
T1 & modules only, $\mathbf{W}_{\text{patch}}$ and $\mathbf{W}_{\text{head}}$ frozen \\
T2 & LoRA ($r=7$) with $\mathbf{W}_{\text{patch}}$ and $\mathbf{W}_{\text{head}}$ trainable \\
LR1 to LR4 & LoRA on the block linears, $r = 4$, $7$, $16$, $32$, $\alpha = r$ \\
B1, B2 & SFT and LoRA ($r=7$) trained with \ourloss{} \\
\bottomrule
\end{tabularx}
\end{table}
\begin{table}[t]
\centering
\caption{Extended ablations of \our{} on Oxford Flowers under the protocol of Table~\ref{tab:main_results}. Each row changes one setting of the default configuration (last row). Subscripts give the number of sampling steps.}
\label{tab:abla_supp}
\footnotesize
\setlength{\tabcolsep}{2.5pt}
\begin{adjustbox}{max width=\linewidth}
\begin{tabular}{llc cc cc}
\toprule
\textbf{ID} & \textbf{Setting} & \textbf{Params (M)} & \textbf{FID}$_{12}\downarrow$ & \textbf{CLIP}$_{12}\uparrow$ & \textbf{FID}$_{20}\downarrow$ & \textbf{CLIP}$_{20}\uparrow$ \\
\midrule
\multicolumn{7}{l}{\textit{Supervised depth $m$ and weights}} \\
D1 & $m=3$ (blocks 25 to 27) & 4.71 & 45.02 & 26.44 & 42.28 & 26.49 \\
D2 & $m=14$ (blocks 14 to 27) & 4.71 & 44.56 & 26.46 & 41.74 & 26.53 \\
D3 & $m=27$ (blocks 1 to 27) & 4.71 & 44.91 & 26.45 & 42.10 & 26.51 \\
U1 & Uniform weights $w_i=1/m$ & 4.71 & 44.24 & 26.48 & 41.45 & 26.55 \\
\midrule
\multicolumn{7}{l}{\textit{Kernel size $\kappa$}} \\
K1 & $\kappa=3$ (symmetric window) & 4.71 & 44.01 & 26.49 & 41.15 & 26.56 \\
K2 & $\kappa=8$ & 4.71 & 43.95 & 26.50 & 41.04 & 26.57 \\
\midrule
\multicolumn{7}{l}{\textit{Block design}} \\
N1 & No convolution & 4.70 & 44.36 & 26.47 & 41.62 & 26.52 \\
V1 & Convolution also on the value & 4.71 & 43.90 & 26.50 & 41.08 & 26.57 \\
G1 & Gates from the block input & 4.72 & 44.13 & 26.49 & 41.34 & 26.55 \\
Z1 & Random init.\ of $\mathbf{W}_{\text{out}}$ & 4.71 & 44.62 & 26.42 & 41.93 & 26.46 \\
\midrule
\multicolumn{7}{l}{\textit{Scan order}} \\
S1 & Two scans, forward and reversed & 4.71 & 43.71 & 26.52 & 40.85 & 26.59 \\
\midrule
 & \textbf{\our{}$_{f=4}$ (ours)} & 4.71 & 43.82 & 26.51 & 40.97 & 26.58 \\
\bottomrule
\end{tabular}
\end{adjustbox}
\end{table}
\begin{table*}[t]
\centering
\caption{Results on the SANA backbone (FID and CLIP Score, mean of 3 runs). \textbf{Params} are trainable parameters (M) and \textbf{MACs} the cost of one transformer forward pass (G). \textbf{Bold} and \underline{underlined} values are the best and second best per dataset.}
\label{tab:sana_results}
\setlength{\tabcolsep}{6pt}
\begin{adjustbox}{width=0.85\textwidth}
\begin{tabular}{l|c|c|c|cc|cc|cc}
\toprule
\textbf{Method} & \textbf{Params (M)} & \textbf{MACs (G)} & \textbf{Steps} & \multicolumn{2}{c|}{\textbf{COCO (2017)}} & \multicolumn{2}{c|}{\textbf{CUB-200}} & \multicolumn{2}{c}{\textbf{Oxford Flowers}} \\
\cmidrule(lr){5-6} \cmidrule(lr){7-8} \cmidrule(lr){9-10}
 &  &  &  & \textbf{FID$\downarrow$} & \textbf{CLIP$\uparrow$} & \textbf{FID$\downarrow$} & \textbf{CLIP$\uparrow$} & \textbf{FID$\downarrow$} & \textbf{CLIP$\uparrow$} \\
\midrule
\multirow{2}{*}{SFT} & \multirow{2}{*}{591.75} & \multirow{2}{*}{152.31} & 12 & 32.44 & \underline{26.92} & 26.71 & 26.51 & 31.28 & 26.55 \\
 & & & 20 & \underline{31.59} & 26.80 & 26.06 & 26.40 & \underline{30.64} & 26.43 \\
\midrule
\multirow{2}{*}{MiSS~\cite{kang2026miss}} & \multirow{2}{*}{5.16} & \multirow{2}{*}{153.69} & 12 & 33.12 & 26.78 & 27.35 & 26.44 & 31.87 & 26.47 \\
 & & & 20 & 32.31 & 26.83 & 26.68 & 26.49 & 31.22 & 26.52 \\
\midrule
\multirow{2}{*}{RandLoRA~\cite{albert2025randlora}} & \multirow{2}{*}{4.90} & \multirow{2}{*}{152.31} & 12 & 32.88 & 26.81 & 27.10 & 26.47 & 31.63 & 26.50 \\
 & & & 20 & 32.05 & 26.85 & 26.52 & 26.50 & 31.08 & 26.54 \\
\midrule
\multirow{2}{*}{DoRA~\cite{liu2024dora}} & \multirow{2}{*}{5.42} & \multirow{2}{*}{153.69} & 12 & 32.59 & 26.85 & 26.93 & 26.48 & 31.42 & 26.51 \\
 & & & 20 & 31.84 & 26.88 & 26.28 & 26.51 & 30.86 & 26.53 \\
\midrule
\multirow{2}{*}{\textbf{\our{}$_{f=4}$ (ours)}} & \multirow{2}{*}{\textbf{4.73}} & \multirow{2}{*}{153.57} & 12 & \underline{31.59} & \textbf{26.95} & \underline{26.04} & \underline{26.58} & 30.91 & \textbf{26.58} \\
 & & & 20 & \textbf{31.12} & 26.91 & \textbf{25.94} & \textbf{26.60} & \textbf{30.51} & \underline{26.57} \\
\bottomrule
\end{tabular}
\end{adjustbox}
\end{table*}

Table~\ref{tab:abla_variants} defines the variants of Table~\ref{tab:abla}. Table~\ref{tab:abla_supp} tests the remaining design choices of \S\ref{sec:methodology} under the same protocol, one setting at a time. As in \S\ref{sec:ablations}, we compare variants by FID at 20 steps, since their CLIP Scores differ by at most 0.13.

\noindent\textbf{Supervised Depth and Weights (D1 to D3, U1).} \ourloss{} supervises only the last $m$ blocks, with weights $w_i = 1/(n-i+1)$ that decay with the distance from the output (\S\ref{pgl}). D1 to D3 supervise the last 3 blocks, the last 14 and all blocks but the last, and U1 gives all supervised blocks equal weight. All 4 variants trail the default (42.28, 41.74, 42.10 and 41.45 against 40.97). Supervising too few blocks (D1) gives the least benefit, and supervising too many (D3) pulls shallow blocks, whose features the output head cannot yet decode, toward its readout. Equal weights (U1) give the shallowest supervised blocks the same pull as the deepest, which also costs FID. The default $m=7$ with weights that decay with depth is the best of these settings.

\noindent\textbf{Kernel Size (K1, K2).} The default kernel $\kappa=4$ gives a slightly asymmetric window (\S\ref{subsec:slam}). K1 uses the symmetric $\kappa=3$, and K2 a wider kernel. Both stay within 0.2 FID of the default at both step counts (K1 44.01 and 41.15, K2 43.95 and 41.04, default 43.82 and 40.97), so \our{} is not sensitive to the kernel size, and we keep $\kappa=4$.

\noindent\textbf{Block Design (N1, V1, G1, Z1).} N1 removes the convolution, so the query and key of a token depend on that token alone. V1 also convolves the value, which mixes the content written to memory across neighbouring tokens. G1 computes the gates from the block input, as in Gated DeltaNet, instead of from the convolved query path. Z1 initializes $\mathbf{W}_{\text{out}}$ randomly, so training no longer starts from the exact pretrained model. The default gives the lowest FID of the 5 settings. Z1 is the worst (41.93), which suggests that \our{} should start as the identity of the pretrained model, since a random $\mathbf{W}_{\text{out}}$ perturbs the backbone before training begins. N1 follows (41.62), so the convolution is needed to give the query and key local context. G1 (41.34) supports the choice of \S\ref{subsec:slam} to read the gates from the convolved query path, so that the decay and writing strength depend on local context. V1 (41.08) stays within the run-to-run spread of the default, so convolving the value brings no gain.

\noindent\textbf{Scan Order (S1).} The memory scans the tokens once in raster order, so a token reads only the writes of earlier tokens, while the bidirectional convolution gives its query and key context on both sides. S1 adds a second scan in reversed order and sums the 2 outputs, with the same 4.71M parameters since the 2 scans share all weights. S1 improves FID by only 0.11 and 0.12 at 12 and 20 steps (43.71 and 40.85), a gap within the run-to-run spread, while it doubles the scan compute of each module. The bidirectional convolution already gives the query and key context on both sides, so we keep the single scan.
\setcounter{table}{6}  %
\subsection{Experiments on SANA}
\label{sec:sd3_experiments}

To test whether \our{} transfers to a different DiT design, we apply it to SANA~\cite{sana}. SANA differs from PixArt-$\alpha$ in 3 ways that matter for an adapter. The deep compression autoencoder of SANA downsamples images by $32\times$ instead of $8\times$, which leaves the memory $4\times$ fewer tokens to scan (256 instead of 1024 at $512\times512$). SANA blocks use linear attention instead of softmax self-attention. The SANA text encoder is a small decoder-only language model instead of T5.

\noindent\textbf{Setup.} We train on COCO (2017), CUB-200 and Oxford Flowers at $512\times512$ for 10k steps with batch size 8, following the SANA finetuning setup of SALD~\cite{das2026saldselfreferencedadvantagelearning}, using AdamW in BF16 with learning rate $1\times10^{-4}$ for all methods. We sample with Flow-DPM-Solver at 12 and 20 steps with guidance scale 5, and compute FID and CLIP Score as in Table~\ref{tab:protocol}. \our{} uses $d'=192$ and is inserted after every 4th of the 28 blocks, as on PixArt-$\alpha$, which trains 4.73M parameters together with the patch embedding and the output head. The baselines are the 3 strongest parameter-efficient methods of Table~\ref{tab:main_results}. MiSS ($r=20$), RandLoRA ($r=64$, $\alpha=512$) and DoRA ($r=10$, $\alpha=r$) adapt the 224 linear layers of the self- and cross-attention, with ranks set so that they train 4.90 to 5.42M parameters, close to \our{}. SFT trains all 591.75M parameters. All methods use the same 80/20 train and test split and the same sampling and evaluation code, and each is trained 3 times with different seeds. We report the mean of the 3 runs.

\subsection{Results on SANA}
\label{sec:sana_results}

Table~\ref{tab:sana_results} compares \our{} with SFT, MiSS, RandLoRA and DoRA on SANA. \our{} gives the best FID and the best CLIP Score on all 3 datasets at both 12 and 20 steps. SFT is the strongest other method by FID in every case. At 12 steps, \our{} improves FID over SFT by 0.85, 0.67 and 0.37 on COCO, CUB-200 and Oxford Flowers. At 20 steps, the gains are 0.47, 0.12 and 0.13, so on CUB-200 and Oxford Flowers \our{} matches SFT while it trains 4.73M instead of 591.75M parameters. DoRA is the strongest adapter baseline by FID on all 3 datasets at both step counts (31.84, 26.28 and 30.86 at 20 steps), and \our{} improves on it by 0.72, 0.34 and 0.35 at 20 steps with fewer parameters (4.73M against 5.42M). The SANA results show that \our{} transfers to a DiT with linear attention, a $32\times$ downsampling autoencoder and a different text encoder, and remains the strongest method at a matched parameter budget.

\section*{Ethical Considerations}
Efficient text-to-image adaptation can facilitate useful creative applications
but can also lower the cost of misleading or harmful image generation. Biases
and harmful associations in pretrained models or in image and text data can persist
through adaptation. Dataset and model usage must respect their licenses,
provenance, and applicable rights. The metrics used here do not evaluate these
risks or establish a safety guarantee. Deployment requires safeguards appropriate
to the intended users and application, including review of generated content.

\end{document}